\documentclass[letterpaper]{article} 

\usepackage{aaai2027}

\usepackage{url}
\usepackage{graphicx} 
\usepackage{natbib}  
\usepackage{caption} 
\usepackage{booktabs}

\usepackage{multirow}
\usepackage[ruled,linesnumbered]{algorithm2e}
\usepackage{subfigure}
\usepackage{xcolor}
\usepackage[toc,title]{appendix}
\usepackage{enumitem}
\usepackage{amsmath}
\usepackage{amsthm}
\usepackage{booktabs}
\usepackage{amssymb}
\usepackage{adjustbox}
\usepackage{makecell}

\usepackage{algpseudocode}

\newcommand{\ie}{\textit{i.e.}}

\definecolor{blue}{RGB}{57,137,185}

\theoremstyle{definition}

\newtheorem{theorem}{Theorem}[section]
\newtheorem{lemma}[theorem]{Lemma}

\newtheorem{definition}[theorem]{Definition}

\newtheorem{proposition}[theorem]{Proposition}

\newcommand{\ourmethod}{\textsc{Graph2Hyper}\xspace}
\newcommand{\samethanks}[1][\value{footnote}]{\footnotemark[#1]}

\usepackage{xspace}
\usepackage{pifont}
\def\eqref#1{Eq.~(\ref{#1})}
\newcommand{\myscale}{0.8}

\title{\textsc{Graph2Hyper}: On-the-Fly Predictor Synthesis with One Hypernetwork \\for Drifting Graph Streams}

\author{
    {Yue Hou\textsuperscript{\rm 1,\rm 2,\rm 3}\thanks{Equal contribution.}, Shangzhe Li\textsuperscript{\rm 4}\samethanks, Junran Wu\textsuperscript{\rm 1,\rm 2}\thanks{Corresponding author.}, Yingke Su\textsuperscript{\rm 3}, Ke Xu\textsuperscript{\rm 1,\rm 2}}
}
\affiliations{
    \textsuperscript{\rm 1}State Key Laboratory of Complex \& Critical Software Environment, Beihang University, Beijing, China\\
    \textsuperscript{\rm 2}Beijing Key Laboratory of AI-Native Data System, Beihang University, Beijing, China\\
    \textsuperscript{\rm 3}Shen Yuan Honors College, Beihang University, Beijing, China\\
    \textsuperscript{\rm 4}Central University of Finance and Economics, Beijing, China\\
    \{hou\_yue, wu\_junran, suyingke, kexu\}@buaa.edu.cn, shangzheli@cufe.edu.cn
}

\begin{document}

\maketitle

\begin{abstract}
Graphs encountered in practice rarely arrive as a single static snapshot. Instead, they are observed as a stream of tasks whose distributions drift over time, and a deployed model is expected to integrate each new task while preserving what it has already learned. A common remedy is to attach a separate classification head to every incoming task. Such a remedy is wasteful in computation and leaves cross-task regularities unexploited. We propose \textsc{Graph2Hyper}, a lean framework that replaces the per-task head paradigm with a single hypernetwork that synthesizes task-conditioned predictors on the fly, conditioned on the current graph alone. The hypernetwork pairs a frozen, task-shared layer that retains cross-task knowledge with a lightweight task-conditioned layer that captures task-dependent variation. To condition this synthesis, we summarize each task into a \emph{task signature} obtained by pooling propagated node representations, and accumulate signatures into a compact \emph{signature bank} that supports rehearsal-free signature matching at inference. To further sharpen within-task discrimination, we introduce \emph{class anchors} that act as dynamic, task-aware biases on node representations through a learnable mapping. We theoretically show that hypernetwork-mediated parameter sharing is functionally equivalent to interpolating across per-task heads, and that this interpolation tightens the continual generalization bound. Extensive experiments demonstrate that \textsc{Graph2Hyper} attains state-of-the-art accuracy while keeping the trainable parameter budget nearly constant as the task stream grows.
\end{abstract}



\section{Introduction}

Graph-structured data in the real world rarely arrives as a single static snapshot. Citation networks accumulate papers from new research areas, social platforms surface posts on emerging topics, recommendation graphs absorb items from previously unseen categories, and large-scale graph foundation models routinely ingest graphs from heterogeneous domains~\cite{cao2023pre}. From a learning standpoint, these scenarios share a common structure. The underlying graph is observed as a \emph{stream of tasks} whose distributions \emph{drift} over time, and a deployed model is expected to absorb each new task while retaining knowledge of those it has seen before~\cite{zhang2024continual,tian2024continual,febrinanto2023graph,zhang2022cglb}. Depending on how the drift manifests, the literature commonly distinguishes three modes within this stream-of-tasks view. \emph{Task-incremental} learning (Task-IL) provides task identities at inference. \emph{Class-incremental} learning (Class-IL) introduces new classes sequentially without revealing task identities. \emph{Domain-incremental} learning (Domain-IL) presents successive tasks drawn from different graph domains. Although these modes differ in the type of drift, the underlying challenge is the same. A model that updates on the current task is liable to overwrite the parameters that mattered for previous ones~\cite{liu2021overcoming}.



Storage and privacy constraints can limit access to earlier graphs, so updating a model on new tasks can lead to \emph{catastrophic forgetting}. Existing approaches address this problem in three ways. Regularization protects parameters important to earlier tasks~\cite{liu2021overcoming}, parameter isolation allocates task-specific subnetworks~\cite{zhang2022hierarchical,zhangsigir23}, and replay reuses data or summaries from previous tasks~\cite{zhou2021overcoming,zhang2022sparsified,zhang2023ricci,niu2024graph,liu2023cat}. These approaches help preserve prior knowledge, but they leave open how to exploit what successive tasks have in common.

One way to approach this question is to identify which information remains useful as the graph distribution changes. Under continual domain shift, EMC shows that compact summaries can preserve informative characteristics of incoming graphs for adaptation~\cite{hou2026emc}. The value of extracting informative structure is also evident in structural entropy methods for graph classification, pooling, and contrastive learning~\cite{wu2022graphclassification,wu2022sep,wu2023sega}. For graph out-of-distribution detection, prior work reduces structural redundancy~\cite{hou2025sego,hou2025redout} or calibrates scores using representations of distributional boundaries~\cite{hou2025dictionary,hou2026baca}. Related work has explored how to suppress noise in signed graphs~\cite{wu2025ridge} and encode graph structure efficiently for classification~\cite{liu2026hashgin}.
Anomaly detection offers related examples of selecting information for a specific decision~\cite{liu2026sica,wang2026icshl,yang2026gnnformer}. Outside graph learning, generative approaches characterize normal patterns and deviations~\cite{zhu2026generative}, and zero-shot visual detectors can adapt prompts to individual inputs~\cite{zhu2024alfa}. In evolving streams, online detectors can adapt their parameters as concepts drift~\cite{zhu2023meter,zhu2026dymeter}.

For drifting graph streams, TPP~\cite{niu2024replay} illustrates the benefit of identifying which task a test sample belongs to. By routing each sample to a separately trained classifier, TPP reports nearly $100\%$ task identification accuracy and $0\%$ forgetting. Training a fresh classifier for each task, however, makes the total classifier parameter count grow linearly with the number of tasks. This raises the question of how to preserve task-specific predictions while sharing what the classifiers learn across tasks.

In this paper, we propose \textbf{\ourmethod}, a lean framework that synthesizes task-conditioned predictors on the fly through a single hypernetwork, conditioned on the current graph alone. Rather than maintaining a separate classifier per task, \ourmethod organizes the problem into a coarse-to-fine hierarchy. At the coarse level, it leverages task-oriented distribution matching to construct a per-task \emph{task signature}, which is accumulated into a compact \emph{signature bank} that supports rehearsal-free signature matching at inference. At the fine level, it introduces \emph{class anchors} that act as dynamic, task-aware biases on node representations to sharpen within-task discrimination. A two-layer hypernetwork, composed of a frozen task-shared layer paired with a lightweight task-conditioned layer, then synthesizes the classifier weights for the current task from its signature. This design captures both task-shared commonalities and task-conditioned distinctions while updating only a small fraction of parameters per task. We theoretically show that parameter sharing in the hypernetwork is functionally equivalent to knowledge transfer across classification heads, and that this hypernetwork-based transfer admits a tighter continual generalization bound than single-step adaptation without transfer. Because \ourmethod conditions classifier synthesis purely on a per-task signature, it is not tied to any particular drift mode. The same architecture is applicable across Task-IL, Class-IL, and Domain-IL streams. We empirically validate \ourmethod on four standard benchmarks under the most challenging Class-IL setting, and additionally examine its robustness under varying task formulations, structural perturbations, and domain-incremental graph streams. The results consistently demonstrate gains over state-of-the-art (SOTA) baselines while keeping the trainable parameter budget nearly constant as the stream grows.

The contributions of this work are as follows:
\begin{itemize} [leftmargin=*,topsep=1.5pt]
  \item We propose a lean framework for rehearsal-free learning on drifting graph streams, termed \ourmethod, in which a single hypernetwork synthesizes task-conditioned predictors on the fly with task-shared knowledge.

  \item We introduce both task signatures and class anchors for coarse-to-fine classification, and derive a tighter error upper bound with cross-task knowledge transfer.

  \item Extensive experiments validate the effectiveness of \ourmethod, showing superior performance over existing SOTA methods across multiple drift modes.
\end{itemize}
\begin{figure*}
    \centering
    \includegraphics[width=.87\linewidth]{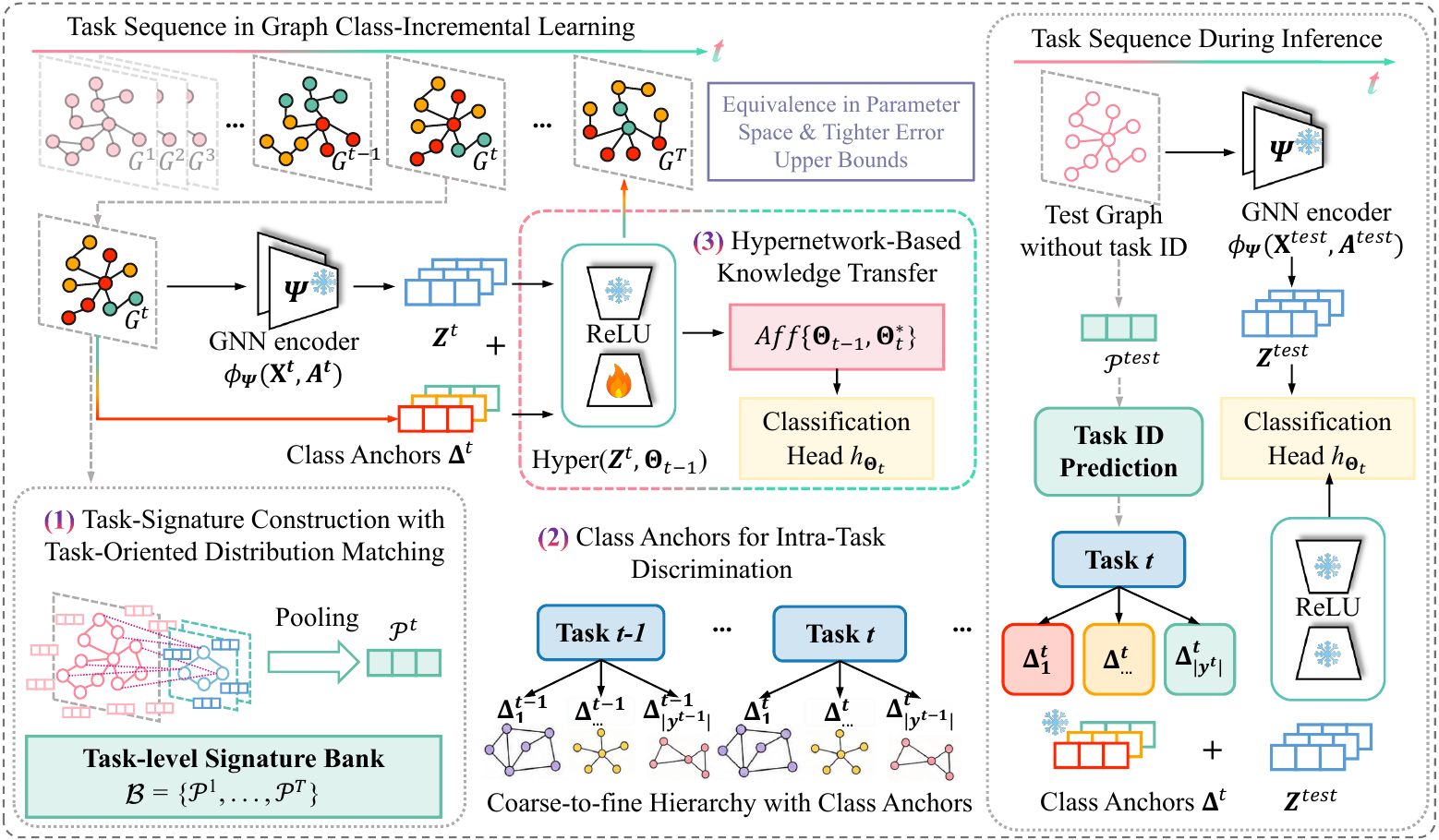}
    \vspace{-0.5em}
    \caption{The framework of \ourmethod.
During training, given a task graph $G^t$, the pre-trained GNN encoder extracts node representations $\mathbf{Z}^t$.
(1) Task-oriented distribution matching constructs a shared task signature stored in a signature bank $\mathcal{B}$.
(2) Class anchors $\Delta^t$ with dynamic biases refine node representations to improve within-task discrimination.
(3) A shared-parameter hypernetwork synthesizes task-conditioned classifier heads while transferring knowledge across tasks, yielding a tighter generalization bound.
During inference, the task signature of test graph $G^{\text{test}}$ is matched against the signature bank to identify its task. The hypernetwork then synthesizes the classifier parameters for node classification on $G^{\text{test}}$. }
    \label{fig:framework}
    \vspace{-0.5em}
\end{figure*}

\section{Preliminaries}
\paragraph{Problem Formulation.}
We consider a learner that receives a stream of graph tasks $\{G^1, \ldots, G^T\}$ where $T$ is the number of tasks observed so far. Each task $t$ is associated with a graph snapshot $G^t = (\mathbf{A}^t, \mathbf{X}^t)$, where $\mathbf{A}^t$ denotes the adjacency matrix, $\mathbf{X}^t \in \mathbb{R}^{N_t \times d}$ is the node attribute matrix with feature dimension $d$, and $y^t$ is the label set of nodes in $G^t$. The drift across the stream may take the form of new classes appearing within the same domain (Class-IL), new tasks with explicit identities at inference (Task-IL), or new graphs from previously unseen domains (Domain-IL). Our framework is not tied to any particular mode. To present the formulation in its most challenging instance, we adopt the Class-IL convention. Each task introduces a disjoint set of classes, \ie, $y^t \cap y^j = \varnothing$, $\forall t \neq j$, so the number of classes grows as $t$ increases. Since the task index $t$ is unobserved at inference, the model must classify each test node into one of the accumulated $\sum_{j=1}^T |y^j|$ classes. The key challenge is to continually adapt to new tasks while avoiding catastrophic forgetting of prior knowledge.

\paragraph{Pre-training for GNN Encoder.}
Following the setup in TPP~\cite{niu2024replay}, we adopt an unsupervised pre-trained GNN as the encoder and keep it frozen for subsequent tasks.
Specifically, from the initial graph $G^{1}$, we construct training triples $(u, v_{+}, v_{-})$, where $v_{+}$ is a positive node sampled from the local neighborhood of $u$, and $v_{-}$ is a negative node sampled from non-neighbors. The node similarity is estimated by a discriminator
$g = \texttt{MLP}(\text{sim}(\cdot, \cdot))$.
The pre-training goal is to increase the semantic similarity between the node
embedding $\mathbf{z}_{u}$ and $\mathbf{z}_{v_{+}}$ while decreasing that
between $\mathbf{z}_{u}$ and $\mathbf{z}_{v_{-}}$.
We formalize the objective as,
\begin{equation}
\mathcal{L}_{\text{pre}}(\mathbf{\Psi}; \mathbf{Z})
= - \sum_{(u,v_{+},v_{-})}
\ln \frac{\exp ( g(\mathbf{z}_{u}, \mathbf{z}_{v_{+}})/\tau )}
{\sum\limits_{{v_{+}, v_{-}}}
\exp ( g(\mathbf{z}_{u}, \mathbf{z}_{v})/\tau )},
\end{equation}
where $\tau$ is the temperature,
$\mathbf{Z} = \texttt{stack}[\phi_{\mathbf{\Psi}}({\mathbf{X}}_{i}, \mathbf{A}_{i})]_{i=1}^{N_1}$ is the embedding obtained by the encoder.

\section{Methodology}

In this section, we elaborate on the proposed lean framework \ourmethod, as shown in Figure~\ref{fig:framework}.
\ourmethod first leverages task-oriented distribution matching to construct task signatures, and further introduces class anchors with dynamic bias to enhance within-task discrimination. To enable continual adaptation on task-conditioned classifiers, a single hypernetwork synthesizes predictor parameters with task-shared knowledge transfer, which allows \ourmethod to achieve a tighter generalization error bound.

\subsection{Hierarchy with Task Signatures and Class Anchors}
A natural strategy for handling drifting graph streams is to first distinguish samples that originate from different tasks, and then differentiate the classes within each task. To this end, we sequentially construct task signatures and class anchors, and fully exploit their hierarchical relationships.

\noindent \textbf{Task Signature Construction with Task-Oriented Distribution Matching.}
Given an input graph $G^{(t)}=\{\bf A,\bf X\}$, the non-parametric feature propagation module is deployed to smooth the node features with $K$-th order as
${\bf H} = {\hat{\bf A}}^K {\bf X}$,
where $\hat{\mathbf{A}} = \tilde{\mathbf{D}}^{-\frac{1}{2}}\tilde{\mathbf{A}}\tilde{\mathbf{D}}^{-\frac{1}{2}}$ denotes the normalized adjacency matrix with self-loops, $\tilde{\mathbf{A}}=\mathbf{A}+\mathbf{I}$, and $\tilde{\mathbf{D}}$ is the corresponding degree matrix.
This propagation operation produces smoothed node representations that capture task-conditioned structural and feature-level statistics.
The proposed framework is not restricted to this particular propagation scheme and can be readily instantiated with alternative non-parametric graph propagation operators, such as SGC~\cite{wu2019simplifying}, depending on desired inductive bias.
\begin{proposition} \label{prop:4.1}
After multi-hop propagation, let ${\bf Z} = {\bf H} \mathbf{\Psi} = {\hat{\bf A}}^{K} {\bf X} \mathbf{\Psi}$ and ${\bf Z}' = {\bf H}' \mathbf{\Psi}$ be the representations of the original graph $G^{(t)}$ and its task signature, respectively, and $\hat{\bf P}$ is the aggregation matrix.
The distribution matching objective can be upper-bounded by:
\begin{equation}
\small
{\mathop{\mathbb{E}}_{{\mathbf{\Psi}} \sim \Phi}}  \left \| {\bf{H}}'{\mathbf{\Psi}}- \hat{\bf P}{\bf{H}}{\mathbf{\Psi}} \right \|^{2}  \leq {\mathop{\mathbb{E}}_{{\mathbf{\Psi} } \sim \Phi}}  \left \| {\bf{H}}'- \hat{\bf P}{\bf{H}} \right \|^{2} \left \| {\mathbf{\Psi}}  \right \|^{2}.
\end{equation}
\end{proposition}

\noindent \textbf{Remark.}
The reformulated distribution matching objective (proof in Appendix~D.1) aims to align the essential semantic information between the sample graph and its task signature.
We further aggregate the representations of the original graph via pooling to compute a trivial closed-form solution
$\mathcal{P}^{(t)} = {\bf H}' = \textsc{Pooling}(\bf H)$, which serves as the task signature reflecting the distribution of the current task.

During the continual process, task signatures of all observed tasks are stored in 
$\mathcal{B}=\{\mathcal{P}^1, \ldots, \mathcal{P}^T\}$.
This signature bank is only utilized during inference and does not participate in rehearsal for subsequent training.
Specifically, when given a test graph $G^{\rm test}$ at test time, we identify its task by matching the test signature against the bank, $\hat{t} = \arg \min (\|\mathcal{P}^{\text{test}}-\mathcal{P}^1\|, \ldots, \|\mathcal{P}^{\text{test}}-\mathcal{P}^T\|)$, where $\|\cdot\|$ represents Euclidean distance and $\hat{t}$ is the matched task index.

\noindent \textbf{Class Anchors for Within-Task Discrimination.}
Since every class within the same task shares the same task signature, it remains necessary to enhance the discrimination of classes inside each task.
To this end, we introduce \emph{class anchors} as dynamic biases that adaptively refine node representations.
Formally, for feature $\mathbf{X}_i^t \in \mathbf{X}^t$ of the $i$-th node, we compute
\begin{equation}
    \Delta_i^t = \mathbf{S}_i^t \Lambda^t,\quad \mathbf{S}_i^t = \texttt{Softmax}(\psi(\mathbf{X}_i^t)),
\end{equation}
where $\mathbf{S}_i^t$ is the within-task assignment weight vector and $\psi(\cdot)$ is a linear projection.
The class anchor list $\Lambda^t$ contains $|y^t|$ learnable vectors corresponding to the classes of the current task.
By augmenting the GNN encoder representations with gated refinements
$\bar{\mathbf{Z}}_i^t = \mathbf{Z}_i^t + \Delta_i^t$,
\ourmethod dynamically pulls together nodes from the same class and pushes apart nodes from different classes, thereby enhancing class-level discrimination while retaining task-level context.

\subsection{Hypernet-based Lean Adaptation}

As the stream of tasks grows, training a separate classification head from scratch for each task incurs significant training overhead, and ignores the regularities that successive tasks share.
Since node classification across different tasks often exhibits shared characteristics, this motivates us to design a lean framework that enables cross-task sharing of model parameters.
In particular, instead of updating all parameters, it suffices to synthesize task-conditioned modifications based on the characteristics of the current task.

\noindent \textbf{Adaptive Parameter Synthesis.}
To capture both the commonalities and distinctions among a sequence of tasks, we utilize a hypernetwork to synthesize the parameters of task-conditioned classifiers on the fly, while adapting only part of the hypernetwork for each new task.
Concretely, our hypernetwork consists of two linear layers. A frozen, task-shared layer preserves cross-task knowledge, and a trainable, task-conditioned layer captures the unique properties of each task.
We denote the frozen pretrained GNN encoder as a fixed feature extractor
$\phi:G^{(t)} \to \mathbb R^d$.
For the $t$-th task, the continually adapted hypernetwork parameters are given by
$\tilde{\mathbf{\Theta}}_t=\mathcal A_t(\mathbf{\Theta}_{t-1})$ or
$\tilde{\mathbf{\Theta}}_t=\text{Hyper}({\bf Z}^{t},\mathbf{\Theta}_{t-1})$,
where $\mathcal A_t(\cdot)$ denotes the adaptation operator on task $t$,
$\text{Hyper}(\cdot,\cdot)$ denotes the hypernetwork, and ${\bf Z}^{t}$ is the task embedding.
Let the classification head be parameterized by $\mathbf{\Theta}\in\mathbb R^d$, with the classifier defined as $\hat h_{\mathbf{\Theta}}(G^{(t)})=\langle \mathbf{\Theta},\phi(G^{(t)})\rangle$.
The classifier inherited from the $(t\!-\!1)$-th task is denoted by $\mathbf{\Theta}_{t-1}$, with shorthand $\hat h_{t-1}(x)=\hat h_{\mathbf{\Theta}_{t-1}}(x)$.
The independently trained classifier on task $t$ is denoted by $\mathbf{\Theta}_t^\star$, with $\hat h_t^\star(x)=\hat h_{\mathbf{\Theta}_t^\star}(x)$.
By sharing a subset of hypernetwork parameters across tasks and performing lightweight adaptation for new tasks, we explicitly enable cross-task knowledge transfer while preserving shared knowledge.

\noindent \textbf{Hypernetwork-Based Knowledge Transfer with Tighter Upper Bounds.}
We theoretically show that knowledge transfer through hypernetwork parameter sharing is equivalent to transferring between classification heads, and further prove that hypernetwork-based adaptation leads to a tighter generalization error upper bound under continual adaptation.

\begin{theorem}[Necessary and Sufficient Equivalence in Parameter Space]
\label{thm:affine_equiv}
Suppose the classification head is linear, \ie,
$\hat h_{\mathbf{\Theta}}(x)=\langle\mathbf{\Theta},\phi(x)\rangle$.
Then the following statements are equivalent:\\
\noindent 1. There exist scalars $w_{t-1},w_t$ (depending on task $t$) such that for all $x$,
\begin{equation}
\hat h_{\tilde{\mathbf{\Theta}}_t}(x)=w_{t-1}\,\hat h_{t-1}(x)+w_t\,\hat h_t^\star(x).
\label{eq:aff-eq-func}
\end{equation}
\noindent 2. There exist scalars $w_{t-1},w_t$ (depending on $t$) such that
\begin{equation}
\tilde{\mathbf{\Theta}}_t =\mathcal A_t(\mathbf{\Theta}_{t-1}) =w_{t-1}\,\mathbf{\Theta}_{t-1}+w_t\,\mathbf{\Theta}_t^\star.
\label{eq:aff-eq-param}
\end{equation}
Moreover, if $\{\phi(x)\}$ spans $\mathbb R^d$, then statement 1 implies statement 2, and conversely, statement 2 implies statement 1.
\end{theorem}

\noindent \textbf{Remark.}
Theorem~\ref{thm:affine_equiv} provides a necessary and sufficient condition.
When the adapted hypernetwork output $\tilde{\mathbf{\Theta}}_t$ lies in the affine span
$\text{Aff}\{\mathbf{\Theta}_{t-1},\mathbf{\Theta}_t^\star\}$,
the functional behavior is exactly equivalent to the interpolation in \eqref{eq:aff-eq-func}.
Conversely, if functional interpolation holds globally, the parameters must be an affine combination.
In other words, the adapted $\tilde{\mathbf{\Theta}}_t$ and the classification head that has transferred cross-task knowledge are equivalent.


\begin{theorem}[First-Order Equivalence and Second-Order Remainder Bound]
\label{thm:first-order}
Suppose that for all $x$, the prediction function $\hat h_{\mathbf{\Theta}}(x)$
is twice differentiable with respect to $\mathbf{\Theta}$.
Let $J_{t-1}(x)=\nabla_{\mathbf{\Theta}} \hat h_{\mathbf{\Theta}}(x)\!\big|_{\mathbf{\Theta}_{t-1}}\in\mathbb R^d$ denote the Jacobian evaluated at $\mathbf{\Theta}_{t-1}$,
and let $H_\xi(x)$ be the Hessian at some intermediate point $\xi$ on the segment between
$\mathbf{\Theta}_{t-1}$ and $\mathbf{\Theta}_t^\star$.
Assume that the spectral norm of the Hessian is bounded: $\|H_\xi(x)\|_2\le M_x$ for all $x$.
Define the parameter difference $\Delta_t=\mathbf{\Theta}_t^\star-\mathbf{\Theta}_{t-1}$,
and for any $a\in[0,1]$, we set
\begin{equation} \label{eq:theta-a}
\tilde{\mathbf{\Theta}}_t=\mathbf{\Theta}_{t-1}+a\,\Delta_t.
\end{equation}
Then for all $x$, the prediction at the adapted parameter $\tilde{\mathbf{\Theta}}_t$ can be decomposed as
\begin{equation}
\begin{aligned}
\hat h_{\tilde{\mathbf{\Theta}}_t}(x) &=(1-a)\,\hat h_{t-1}(x)+a\,\hat h_t^\star(x)+\mathcal{R}_t(x), \\
|\mathcal{R}_t(x)| &\le \tfrac12\,M_x\,a(1-a)\,\|\Delta_t\|_2^2,
\label{eq:first-order}
\end{aligned}
\end{equation}
where the remainder term $\mathcal{R}_t(x)$ arises from the second-order expansion.
In particular, when the classification head is linear, $M_x=0$, the remainder vanishes,
and the equality reduces to an exact interpolation between $\hat h_{t-1}$ and $\hat h_t^\star$.
\end{theorem}

Let the loss be $\ell(y,\hat h(x))$, convex in its second argument and $\rho$-Lipschitz.
Define the expected risk $\epsilon_t(\hat h)=\mathbb E_{(x,y)\sim\mathcal D_t}[\ell(y,\hat h(x))]$.
Let
\begin{equation}
\hat h_a(x)=(1-a)\hat h_{t-1}(x)+a\hat h_t^\star(x),
\quad
\tilde h(x)=\hat h_{\tilde{\mathbf{\Theta}}_t}(x),
\end{equation}
where $\tilde{\mathbf{\Theta}}_t$ is given by \eqref{eq:theta-a}.
The transfer from interpolation to a risk bound is stated in Theorem~\ref{thm:risk-transfer}.

\begin{theorem}[Risk Transfer Bound from Interpolation to Adaptation]
\label{thm:risk-transfer}
Under the conditions of Theorem \ref{thm:first-order}, for any $a\in[0,1]$, we have
\begin{equation} \small
\epsilon_t(\tilde h)
\le
(1-a)\,\epsilon_t(\hat h_{t-1})
+a\,\epsilon_t(\hat h_t^\star)
+\rho\,\mathbb E_{x\sim\mathcal D_t}\big[|\mathcal{R}_t(x)|\big],
\label{eq:risk-transfer}
\end{equation}
where $\mathcal{R}_t(x)$ is given in \eqref{eq:first-order}.
When the head is linear, $\mathcal{R}_t(x)=0$, and \eqref{eq:risk-transfer} reduces to a strict convex combination bound.
\end{theorem}

\noindent\textbf{Remark.}
By Theorem \ref{thm:affine_equiv} and ~\ref{thm:first-order},
if the hypernetwork-synthesized parameters satisfy the form
$\tilde{\mathbf{\Theta}}_t \doteq (1-a)\,\mathbf{\Theta}_{t-1}+a\,\mathbf{\Theta}_t^\star$
(equality for linear heads, first-order approximation for general nonlinear heads),
then at the functional level the model is equivalent to interpolating between task-conditioned heads.
This shows that {hypernetwork-based adaptation with cross-task knowledge sharing is effectively equivalent to transferring the capability of classification heads across tasks},
with risk behavior controlled by \eqref{eq:risk-transfer}.


\begin{table*}[!t]
\centering
\resizebox{.93\linewidth}{!}{
\begin{tabular}{c|c|cc|cc|cc|cc}
\toprule

\multirow{2}{*}{\textbf{Methods}} & \multirow{2}{*}{{Replay}} & \multicolumn{2}{c|}{\textbf{CoraFull}} & \multicolumn{2}{c|}{\textbf{Arxiv}}  & \multicolumn{2}{c|}{\textbf{Reddit}} & \multicolumn{2}{c}{\textbf{Products}} \\ 
\cmidrule(lr){3-4} \cmidrule(lr){5-6} \cmidrule(lr){7-8} \cmidrule(lr){9-10} 
& & AA/\% $\uparrow$  & AF/\% $\uparrow$  & AA/\% $\uparrow$  & AF/\% $\uparrow$ & AA/\% $\uparrow$  & AF/\% $\uparrow$ & AA/\% $\uparrow$  & AF/\% $\uparrow$ \\ 
                    
\midrule
Fine-tune  & $\times$ &3.5±0.5  &-95.2±0.5  &4.9±0.0  &-89.7±0.4  &5.9±1.2    &-97.9±3.3  &7.6±0.7  &-88.7±0.8 \\
Joint & $\times$ & 81.2±0.4 & NA              &51.3±0.5 & NA               &97.1±0.1  & NA               &71.5±0.1 & NA\\
Oracle Model & $\times$   &95.5±0.2 & NA            &90.3±0.4  & NA            & 99.5±0.0  & NA             &95.3±0.8  & NA \\ 
\midrule \midrule
EWC     & $\times$    &52.6±8.2 &-38.5±12.1  &8.5±1.0  &-69.5±8.0  &10.3±11.6  &-33.2±26.1  &23.8±3.8 &-21.7±7.5 \\
MAS     & $\times$    &6.5±1.5  &-92.3±1.5  &4.8±0.4  &-72.2±4.1  &9.2±14.5   &-23.1±28.2  &16.7±4.8 &-57.0±31.9 \\
GEM     & $\times$    &8.4±1.1  &-88.4±1.4  &4.9±0.0  &-89.8±0.3  &11.5±5.5   &-92.4±5.9  &4.5±1.3  &-94.7±0.4 \\
LwF    & $\times$     &33.4±1.6 &-59.6±2.2  &9.9±12.1  &-43.6±11.9  &86.6±1.1  &-9.2±1.1   &48.2±1.6 &-18.6±1.6 \\
TWP    & $\times$     &62.6±2.2 &-30.6±4.3  &6.7±1.5  &-50.6±13.2  &8.0±5.2    &-18.8±9.0  &14.1±4.0 &-11.4±2.0 \\
ERGNN  & \checkmark    &34.5±4.4 &-61.6±4.3  &21.5±5.4 &-70.0±5.5  &82.7±0.4  &-17.3±0.4  &48.3±1.2 &-45.7±1.3 \\
SSM-uniform & \checkmark &73.0±0.3 &-14.8±0.5  &47.1±0.5 &-11.7±1.5  &94.3±0.1  &-1.4±0.1   &62.0±1.6 &-9.9±1.3 \\
SSM-degree & \checkmark &75.4±0.1 &-9.7±0.0 &48.3±0.5 &-10.7±0.3  &94.4±0.0  &-1.3±0.0   &63.3±0.1 &-9.6±0.3 \\
SEM-curvature & \checkmark &77.7±0.8 &-10.0±1.2  &49.9±0.6  &-8.4±1.3   &96.3±0.1   &-0.6±0.1 &65.1±1.0  &{-9.5±0.8} \\
CaT & \checkmark &80.4±0.5&-5.3±0.4&48.2±0.4&-12.6±0.7&97.3±0.1&-0.4±0.0&70.3±0.9&-4.5±0.8\\
DeLoMe & \checkmark &81.0±0.2 &-3.3±0.3 &50.6±0.3   &5.1±0.4  &97.4±0.1& {-0.1±0.1} &67.5±0.7 &-17.3±0.3\\ 
OODCIL & \checkmark &71.3±0.5&-1.1±0.1&19.3±1.4&-1.0±0.4&79.3±0.8&\underline{-0.1±0.0}&41.6±0.9&-1.6±0.4\\

DMSG & \checkmark & {77.8±0.3} & \underline{-0.5±0.5} & {50.7±0.4} & {-1.9±1.0} &  {98.1±0.0} & {0.9±0.1} & {66.0±0.4} & \underline{-0.9±1.6} \\

TPP & $\times$ & \underline{93.4±0.4} & \textbf{0.0±0.0} & \underline{85.4±0.1} & \textbf{0.0±0.0} &\underline{99.5±0.0} & \textbf{0.0±0.0} & \underline{94.0±0.5} & \textbf{0.0±0.0} \\

\midrule
\textbf{\ourmethod} & $\times$ & \textcolor{blue}{\textbf{94.8±0.6}} & \textcolor{blue}{\textbf{0.0±0.0}} & \textcolor{blue}{\textbf{87.2±0.7}} & \textcolor{blue}{\textbf{0.0±0.0}} & \textcolor{blue}{\textbf{99.5±0.1}} & \textcolor{blue}{\textbf{0.0±0.0}} & \textcolor{blue}{\textbf{94.7±1.7}} & \textcolor{blue}{\textbf{0.0±0.0}} \\
 
\bottomrule
\end{tabular}
}
\caption{Performance (\% ± standard deviation) under the GCIL setting on four large datasets. 
The results of baselines are derived from the published works.
``$\uparrow$'' denotes that a higher value represents better performance. Oracle Model can get access to the data of all tasks and task IDs, \ie, it obtains the upper bound performance. 
`NA' is short for Not Applicable.
The best results are shown in \textcolor{blue}{\textbf{bold}} and the runner-ups are \underline{underlined}.}
\label{cil}
\vspace{-0.5em}
\end{table*}

\begin{lemma}[Error Upper Bound without Cross-Task Knowledge Transfer]
\label{bound1}
Let $\tilde{\mathbb{P}}_\mathcal{S}$ and $\tilde{\mathbb{P}}_\mathcal{T}$ denote the induced distribution over the feature space for each distribution $\mathbb{P}_\mathcal{S}$ and $\mathbb{P}_\mathcal{T}$ over the original input space. The following inequality holds for the risk $\epsilon_{0}^\mathcal{T}(\hat{h})$ with single step adaptation on the target distribution $\mathbb{P}_\mathcal{T}$:
\begin{equation}
\begin{aligned}
\epsilon_{0}^\mathcal{T}(\hat{h}) \leq \min\{\epsilon^\mathcal{S}(h^\mathcal{S}, h^\mathcal{T}), \epsilon^\mathcal{T}(h^\mathcal{S}, h^\mathcal{T})\} \\+ \epsilon^\mathcal{S}(\hat{h}) + d_{\mathcal{H}}(\tilde{\mathbb{P}}_\mathcal{S}, \tilde{\mathbb{P}}_\mathcal{T}),
\end{aligned}
\end{equation}
where $d_{\mathcal{H}}$ represents the $\mathcal{H}$-divergence.
\end{lemma}

\begin{theorem}[Error Upper Bound with Continual Cross-Task Knowledge Transfer]
\label{bound3}
Let $\tilde{\mathbb{P}}_{G_{t-1}}$ and $\tilde{\mathbb{P}}_{G^t}$ denote the induced feature distributions of two consecutive target graphs at steps $t{-}1$ and $t$. The risk $\epsilon_{t}(\hat{h})$ with state-evolving signatures (with mixed weight $w_{t-1} + w_t = 1$, $w_{t-1}, w_t \geq 0$, and $\hat{h} = w_{t-1} \hat{h}_{t-1} + w_t \hat{h}_t$) is upper bounded by:
\begin{equation}
\epsilon_t(\hat{h}) \leq \epsilon_t(\hat{h}, h_{t-1}) + \epsilon_t(h_{t-1}, h_t).
\end{equation}
\end{theorem}

\noindent \textbf{Remark.}
According to Lemma~\ref{bound1} and Theorem~\ref{bound3}, we conclude that
the error bound $\epsilon_{t}(\hat{h})$ under continual cross-task knowledge transfer is \textbf{tighter} than that obtained without transfer.

\noindent \textbf{Optimization Objective of Hypernetwork.}
For the $t$-th task, the continually adapted hypernetwork parameters are optimized by minimizing a node classification loss:
\begin{equation}\label{gp_learning}
\small
    \min_{\mathbf{\Theta}_{t}} \mathbb{E}_{G^t\sim Y^t}  \ell_{\text{CE}}(\hat{y}_i^t, y_i^t), \ \hat{y}_i^t = h_{\mathbf{\Theta}_{t}}\circ [\phi_\mathbf{\Psi}(\mathbf{X}_{i}, \mathbf{A}_{i}) + \Delta_i^t],
\end{equation}
where $y^t_i$ is the ground-truth label of node $i$ from $G^t$, $\hat{y}^t_i \in \hat{Y}^t$ is the predicted label, and $\ell_{\text{CE}(\cdot)}$ is a cross-entropy loss.
\section{Experiments}

In this section, we empirically evaluate the effectiveness of the proposed \ourmethod.
\footnote{The code of \ourmethod is available at {https://github.com/name-is-what/Graph2Hyper}.}
In particular, we aim to investigate the following research questions:
\begin{itemize}  [leftmargin=*,noitemsep,topsep=1.5pt]
    \item \textbf{\textcolor{blue}{RQ1}:} How effective is \ourmethod compared with existing Class-IL setting baselines on standard benchmarks?
    \item \textbf{\textcolor{blue}{RQ2}:} What are the impacts of different components of \ourmethod on the effectiveness?
    \item \textbf{\textcolor{blue}{RQ3}:} How robust is \ourmethod under varying task formulations and across different drift modes of streams?
    \item \textbf{\textcolor{blue}{RQ4}:} How sensitive is \ourmethod to its parameters?
\end{itemize}

\begin{table*}[t]
  \centering

  \resizebox{.9\linewidth}{!}{
    \begin{tabular}{c|cc|cc|cc|cc}
    \toprule
    \multirow{2}[0]{*}{\textbf{Methods}} & \multicolumn{2}{c|}{\textbf{CoraFull}} & \multicolumn{2}{c|}{\textbf{Arxiv}} & \multicolumn{2}{c|}{\textbf{Reddit}} & \multicolumn{2}{c}{\textbf{Products}} \\
    \cmidrule(lr){2-3} \cmidrule(lr){4-5} \cmidrule(lr){6-7} \cmidrule(lr){8-9} 
         & AA/\% $\uparrow$  & AF/\% $\uparrow$  & AA/\% $\uparrow$  & AF/\% $\uparrow$ & AA/\% $\uparrow$  & AF/\% $\uparrow$ & AA/\% $\uparrow$  & AF/\% $\uparrow$ \\ 
    \midrule
    \textit{w/o Class-A} & 58.55±1.54 & 0.00±0.00 & 64.31±1.84 & 0.00±0.00 & 75.294±3.52 & 0.00±0.00 & 60.16±2.00 & 0.00±0.00 \\
    \textit{w/o Task-S} & 2.38±0.06 & -5.32±0.32 & 4.81±0.05 & -4.79±0.95 & 4.98±0.09 & -12.95±0.48 & 4.07±0.07 & -8.35±0.27 \\
    
    \midrule
    \midrule

{\textit{w/o bias}} &56.68±1.39 &0.00±0.00 &63.78±1.59 &0.00±0.00 &78.81±1.78 &0.00±0.00 &58.87±1.04 &0.00±0.00 \\
    
    \textit{Single head} & 91.31±0.83 & -4.34±1.52 & 76.76±0.99 & -3.84±1.52 & 93.45±2.40 & -8.74±1.38 & 86.87±1.01 & -2.7±1.54 \\
    \textit{Freeze 1} & 94.48±0.38 & 0.00±0.00 & 85.19±1.37 & 0.00±0.00 & 99.21±1.79 & 0.00±0.00 & 92.29±1.48 & 0.00±0.00 \\
    \textit{Freeze 2} & 94.71±0.25 & 0.00±0.00 & 84.62±1.16 & 0.00±0.00 & 98.92±2.13 & 0.00±0.00 & 90.96±0.42 & 0.00±0.00 \\
    \textit{Train Both}  & \textbf{95.27±0.31} & 0.00±0.00 & \underline{86.71±1.16} & 0.00±0.00 & \underline{99.42±0.62} & 0.00±0.00 & \underline{94.69±1.48} & 0.00±0.00 \\
    \midrule
    \textbf{\ourmethod} & \underline{94.83±0.55} & 0.00±0.00 & \textbf{87.18±0.69} & 0.00±0.00 & \textbf{99.47±0.06} & 0.00±0.00 & \textbf{94.71±1.65} & 0.00±0.00 \\
    \bottomrule
    \end{tabular}%
    }
      \caption{Ablation study results of \ourmethod and its variants. The best results are \textbf{bold} and the runner-ups are \underline{underlined}.}
  \label{tab:abla}%
  \vspace{-1em}
\end{table*}%

\subsection{Experimental Settings}
\noindent\textbf{Evaluation Protocol.}
We evaluate \ourmethod under the most challenging instance of drifting graph streams, where new classes arrive sequentially and task identities are unobserved at inference (\ie, the Class-IL setting). This protocol follows the widely adopted CGLB benchmark~\cite{zhang2022cglb} and aligns the evaluation with all forget-free, rehearsal-free baselines we compare against.

\noindent\textbf{Datasets.}
Following the CGLB protocol~\cite{zhang2022cglb}, four public graph datasets are employed, including CoraFull~\cite{mccallum2000automating}, Arxiv~\cite{hu2020open}, Reddit~\cite{hamilton2017representation}, and Products~\cite{hu2020open}.
Specifically, CoraFull and Arxiv are citation networks, Reddit is derived from posts on the Reddit platform, and Products is a co-purchasing network extracted from Amazon. For all datasets, each task is defined to include exactly two classes~\cite{zhang2022cglb}. 

\noindent\textbf{Baselines.}
We compare \ourmethod against two categories of SOTA continual learning baselines.
\ding{182} General continual learning baselines: EWC~\cite{kirkpatrick2017overcoming}, LwF~\cite{li2017learning}, GEM~\cite{lopez2017gradient} and MAS~\cite{aljundi2018memory}.
\ding{183} Graph-specific continual learning baselines: ERGNN~\cite{zhou2021overcoming}, TWP~\cite{liu2021overcoming}, SSM~\cite{zhang2022sparsified}, SEM~\cite{zhang2023ricci}, CaT~\cite{liu2023cat}, DeLoMe~\cite{niu2024graph}, and TPP~\cite{niu2024replay}.
In addition, we include two further baselines: \textbf{Fine-Tune} and \textbf{Joint}. The Fine-Tune baseline incrementally fine-tunes the model from previous tasks without any continual learning strategy. 
The Joint baseline is an oracle model that has access to all graphs simultaneously and performs continual learning across full dataset of all tasks. 

\begin{figure*}
    \centering
    \includegraphics[width=.7\linewidth]{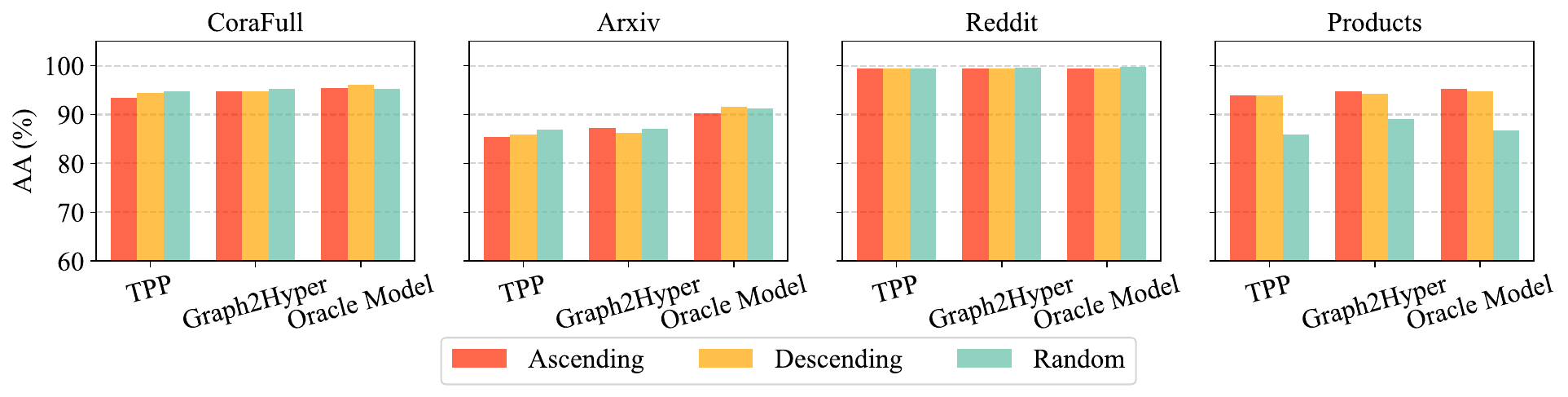}
    \vspace{-0.5em}
    \caption{Performance of \ourmethod, TPP and Oracle Model under different task orders.}
    \label{fig:bar-seq}
    \vspace{-0.5em}
\end{figure*}

\subsection{Overall Performance Comparison (\textcolor{blue}{\textbf{RQ1}})} \label{sec:overall}

To answer RQ1, we compare \ourmethod with representative baselines in Table~\ref{cil}, where \ourmethod~{\textbf{achieves the best performance across all four datasets}}.
Specifically, we can draw the following key observations.
\ding{182} As shown by the Fine-Tune results, directly fine-tuning the model learned from previous tasks on the current task data leads to severe performance degradation, since the knowledge from earlier tasks is easily overwritten by the new tasks.
\ding{183} Among the existing baselines, methods originally proposed for Euclidean data generally fail to achieve satisfactory performance on graph streams, which confirms that the unique properties of graph data must be taken into account. In addition, replay-based methods consistently outperform other baselines, demonstrating the effectiveness of using an external memory buffer to mitigate catastrophic forgetting. However, these methods still suffer from forgetting, as well as from inter-task separation issues.
\ding{184} Both \ourmethod and the baseline TPP are fully forget-free approaches, achieving an AF value of zero across all four datasets. Thanks to the design of task-shared knowledge transfer, \ourmethod can outperform TPP in terms of overall average performance, while only requiring a single hypernetwork to synthesize classifier parameters.
\ding{185} The Oracle Model is allowed to access all previously seen data and is provided with task identities for classification. By relaxing the setting constraints and enlarging the available data, the Oracle Model represents the upper bound of performance under this evaluation protocol. \ourmethod not only surpasses all baselines but also {\textbf{achieves comparable AA}} to the Oracle Model {\textbf{with significantly fewer trainable parameters}}.
\ding{186} It is worth noting that some replay-based methods yield positive AF values, but this does not imply that our zero forgetting is undesirable. These methods gradually accumulate knowledge of past tasks through rehearsal during subsequent learning, which can even improve performance on earlier tasks.


\subsection{Ablation Studies (\textcolor{blue}{\textbf{RQ2}})} \label{subsec:ablation}
We analyze the effectiveness of the two variants:

\begin{itemize} [leftmargin=*,noitemsep,topsep=1.5pt]
    \item \textbf{\textit{w/o Class-A}:} remove class anchors with dynamic bias.
    \item \textbf{\textit{w/o Task-S}:} remove task signatures from task-oriented distribution matching.
\end{itemize}

Results are presented in Table~\ref{tab:abla}. Removing the class anchors affects within-task classification. Although the model can still match the correct task at inference, the lack of fine-grained discrimination leads to suboptimal performance. In contrast, removing the task signature directly prevents the model from distinguishing tasks, which causes confusion among all classes under the current evaluation protocol. Overall, \ourmethod outperforms the two variants, \ie~``\textit{w/o Class-A}'' and ``\textit{w/o Task-S}'', validating its indispensable effectiveness.

\begin{figure*}[!t]
    \begin{minipage}{0.5\textwidth}
        \centering
        \includegraphics[width=\linewidth]{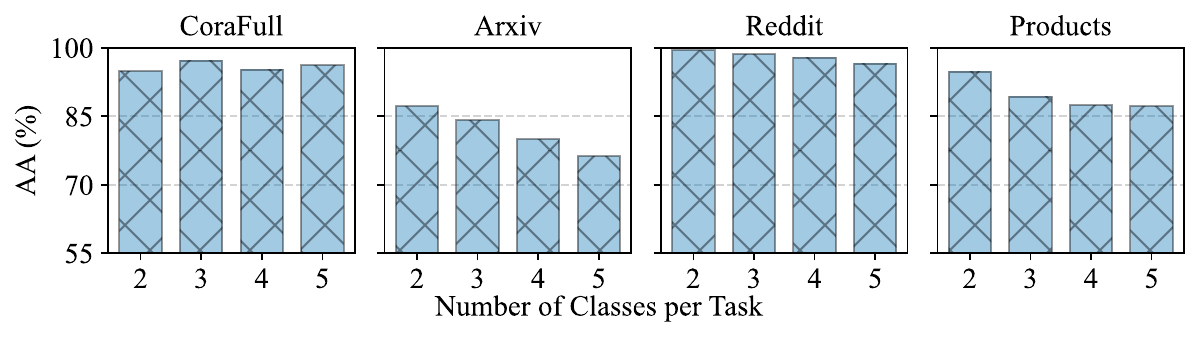}
        \vspace{-2em}
        \caption{Robustness to the number of classes.}
        \label{fig:robu-C}
    \end{minipage}
    \begin{minipage}{0.5\textwidth}
        \centering
        \includegraphics[width=\linewidth]{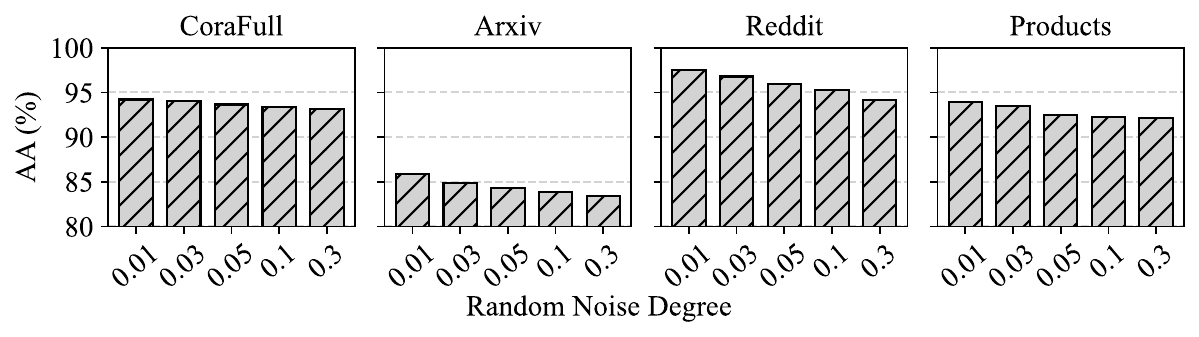}
        \vspace{-2em}
        \caption{Robustness to structural noise.}
        \label{fig:robu-noise}
    \end{minipage}
\vspace{-0.5em}
\end{figure*}

\begin{figure*}[!t]
    \begin{minipage}{0.5\textwidth}
        \centering
        \includegraphics[width=.98\linewidth]{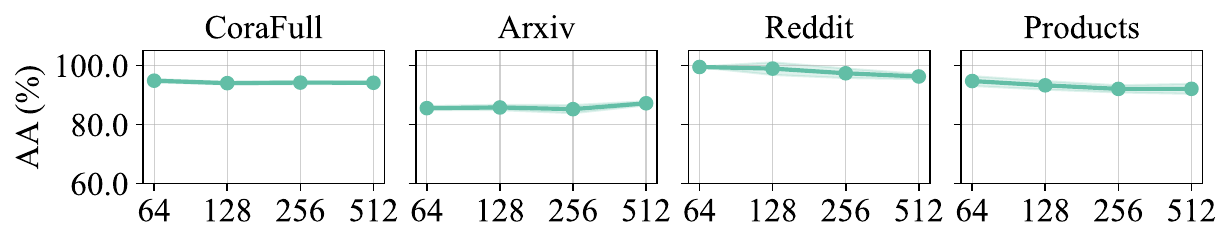}
        \vspace{-0.5em}
        \caption{The sensitivity of parameter $dim_1$.}
        \label{fig:sensi-hyper}
    \end{minipage}
    \begin{minipage}{0.5\textwidth}
        \centering
        \includegraphics[width=.98\linewidth]{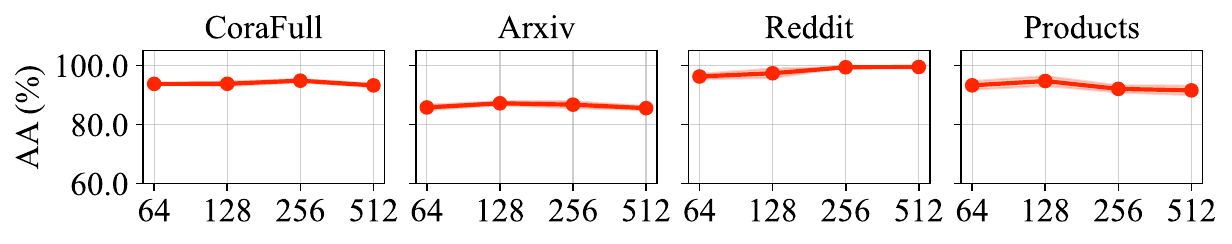}
        \vspace{-0.5em}
        \caption{The sensitivity of parameter $dim_2$.}
        \label{fig:sensi-gnn}
    \end{minipage}
\vspace{-1em}
\end{figure*}

In addition, we further analyze several additional variants:

\begin{itemize}[leftmargin=*,noitemsep,topsep=1.5pt]
    \item {\textbf{\textit{w/o bias}:} a finer-grained ablation by removing the dynamic bias term.}
    \item \textbf{\textit{Single head}:} hypernetwork synthesizes a single classifier for task-conditioned node classification.
    \item \textbf{\textit{Freeze 1}:} the first layer of hypernetwork is frozen and does not participate in parameter sharing.
    \item \textbf{\textit{Freeze 2}:} the second layer of hypernetwork is frozen and does not participate in parameter sharing.
    \item \textbf{\textit{Train Both}:} both linear layers of hypernetwork are trained from scratch.
\end{itemize}

Specifically, \ding{182} without the dynamic bias, the classifier head no longer uses class anchor information and instead relies directly on the representation of the current sample. Since the class anchors provide representative information while the raw sample contains additional noise, the performance decreases. However, this does not prevent the classifier head from being synthesized correctly, so the method still maintains forget-free behavior. \ding{183} Using only a single classifier head for task-conditioned node classification achieves competitive performance that surpasses many existing baselines, but it cannot fully avoid forgetting. This highlights the effectiveness of \ourmethod in addressing adaptation in continual learning. \ding{184} Freezing either of the hypernetwork's linear layers impairs cross-task knowledge transfer. Although the method does not completely fail, its performance is negatively affected. \ding{185} Training both layers from scratch also achieves strong results. However, given that the current design of \ourmethod substantially reduces the number of trainable parameters, it remains more effective and efficient.

\subsection{Robustness Across Task Formulations and Drift Modes (\textcolor{blue}{\textbf{RQ3}})}
\label{sec:rq3}


\noindent\textbf{Robustness to Different Task Orders.}
For task formulation, we assign two distinct node classes to each task and follow commonly strategy in~\cite{zhang2022cglb,niu2024graph} to ensure fair comparisons in ascending task order.
To further evaluate robustness to task ordering, we construct additional task sequences by splitting classes in descending numerical order and in random order, respectively.
As shown in Figure~\ref{fig:bar-seq}, \ourmethod consistently exhibits robustness comparable to baselines under all three task orderings, indicating that its performance is not sensitive to the specific ordering of tasks.

\noindent\textbf{Robustness to Number of Classes per Task.}
Beyond the default protocol with two classes per task, we further vary the number of classes from 2 to 5. The hypernetwork synthesizes classifiers with the corresponding output dimensions, and performance remains stable as shown in Figure~\ref{fig:robu-C}.

\noindent\textbf{Robustness to Structural Noise in Graphs.}
To evaluate robustness under noisy graph structures, we further introduce random structural perturbations into the input graphs by randomly adding or removing edges with varying noise ratios.
The results are reported in Figure~\ref{fig:robu-noise}.
We find that \ourmethod maintains competitive performance as the noise level increases.
Moreover, the accuracy of task identification at inference remains largely unaffected by structural noise, indicating that the task signature mechanism provides stable task identification under graph perturbations.

\noindent\textbf{Robustness to Domain-Incremental Drift.}
To evaluate whether \ourmethod remains effective when the drift of the stream originates from heterogeneous graph domains rather than from new classes alone, we construct multi-domain task sequences in which successive tasks are drawn from different graph sources. The signature bank is updated as new domains arrive, and the hypernetwork synthesizes a corresponding classifier head for each domain. 

\subsection{Parameter Study (\textcolor{blue}{\textbf{RQ4}})}

\noindent \textbf{Sensitivity Analysis of Hypernetwork Hidden Dimension.}
To measure the effect of hypernetwork capacity, we vary the hidden dimension $dim_1$ over $\{64,128,256,512\}$. As Figure~\ref{fig:sensi-hyper} shows, the best setting varies across datasets, suggesting that the capacity needed to synthesize an effective classifier depends on the task.

\noindent \textbf{Sensitivity Analysis of GNN Encoder Output Dimension.}
We further examine the impact of the GNN encoder output dimension $dim_2$ in Figure~\ref{fig:sensi-gnn}, \ourmethod demonstrates robustness to reasonable choices of $dim_2$.

\section{Conclusion}
In this paper, we present a lean framework for learning on drifting graph streams, termed \textbf{\ourmethod}.
Concretely, we construct task signatures via distribution matching, and introduce class anchors with dynamic bias to enhance within-task discrimination.
A single hypernetwork synthesizes task-conditioned classifiers on the fly, enabling cross-task knowledge transfer with reduced trainable parameters and a tighter error bound under continual optimization.
Extensive experiments on multiple benchmarks demonstrate the superiority of \ourmethod, and additional studies on domain-incremental graph streams further confirm that the framework adapts to drift modes beyond the class-incremental setting.
A natural direction for future work is to extend \ourmethod to fully online, streaming-graph settings with continuously arriving edges and nodes, in order to  advance scalability and real-world applicability.

\section*{Acknowledgements}

This work is supported by NSFC (Grant Nos. U25B2070, T2588101 and 62336003), by the Beijing Natural Science Foundation (Z230001), by the CCSE project (SKLCCSE-2026ZX-07), and by the Academic Excellence Foundation of BUAA for PhD Students.
\bibliography{reference.bib}

@inproceedings{liu2023cat,
  title={Cat: Balanced continual graph learning with graph condensation},
  author={Liu, Yilun and Qiu, Ruihong and Huang, Zi},
  booktitle={2023 IEEE International Conference on Data Mining (ICDM)},
  pages={1157--1162},
  year={2023},
  organization={IEEE}
}

@inproceedings{he2023dynamically,
  title={Dynamically Expandable Graph Convolution for Streaming Recommendation},
  author={He, Bowei and He, Xu and Zhang, Yingxue and Tang, Ruiming and Ma, Chen},
  booktitle={Proceedings of the ACM Web Conference 2023},
  pages={1457--1467},
  year={2023}
}

@inproceedings{zhou2021overcoming,
  title={Overcoming catastrophic forgetting in graph neural networks with experience replay},
  author={Zhou, Fan and Cao, Chengtai},
  booktitle={Proceedings of the AAAI Conference on Artificial Intelligence},
  volume={35},
  pages={4714--4722},
  year={2021}
}

@inproceedings{liu2021overcoming,
  title={Overcoming catastrophic forgetting in graph neural networks},
  author={Liu, Huihui and Yang, Yiding and Wang, Xinchao},
  booktitle={Proceedings of the AAAI conference on artificial intelligence},
  volume={35},
  pages={8653--8661},
  year={2021}
}

@inproceedings{sun2023self,
  title={Self-supervised continual graph learning in adaptive riemannian spaces},
  author={Sun, Li and Ye, Junda and Peng, Hao and Wang, Feiyang and Philip, S Yu},
  booktitle={Proceedings of the AAAI Conference on Artificial Intelligence},
  volume={37},
  pages={4633--4642},
  year={2023}
}

@inproceedings{wang2022lifelong,
  title={Lifelong graph learning},
  author={Wang, Chen and Qiu, Yuheng and Gao, Dasong and Scherer, Sebastian},
  booktitle={Proceedings of the IEEE/CVF conference on computer vision and pattern recognition},
  pages={13719--13728},
  year={2022}
}

@InProceedings{evolve,
  title={Towards Robust Graph Incremental Learning on Evolving Graphs},
  author={Su, Junwei and Zou, Difan and Zhang, Zijun and Wu, Chuan},
  booktitle={Proceedings of the 40th International Conference on Machine Learning},
  pages={32728--32748},
  year={2023},
  volume={202},
  series={Proceedings of Machine Learning Research},
  month={23--29 Jul},
  publisher={PMLR},
}

@inproceedings{rakaraddi2022reinforced,
  title={Reinforced continual learning for graphs},
  author={Rakaraddi, Appan and Siew Kei, Lam and Pratama, Mahardhika and De Carvalho, Marcus},
  booktitle={Proceedings of the 31st ACM International Conference on Information \& Knowledge Management},
  pages={1666--1674},
  year={2022}
}

@inproceedings{zhangsigir23,
author = {Zhang, Peiyan and Yan, Yuchen and Li, Chaozhuo and Wang, Senzhang and Xie, Xing and Song, Guojie and Kim, Sunghun},
title = {Continual Learning on Dynamic Graphs via Parameter Isolation},
year = {2023},
isbn = {9781450394086},
publisher = {Association for Computing Machinery},
address = {New York, NY, USA},
url = {https://doi.org/10.1145/3539618.3591652},
doi = {10.1145/3539618.3591652},
booktitle = {Proceedings of the 46th International ACM SIGIR Conference on Research and Development in Information Retrieval},
pages = {601–611},
numpages = {11},
series = {SIGIR '23}
}

@inproceedings{perini2022learning,
  title={Learning on streaming graphs with experience replay},
  author={Perini, Massimo and Ramponi, Giorgia and Carbone, Paris and Kalavri, Vasiliki},
  booktitle={Proceedings of the 37th ACM/SIGAPP Symposium on Applied Computing},
  pages={470--478},
  year={2022}
}

@inproceedings{zhang2022sparsified,
  title={Sparsified Subgraph Memory for Continual Graph Representation Learning},
  author={Zhang, Xikun and Song, Dongjin and Tao, Dacheng},
  booktitle={2022 IEEE International Conference on Data Mining (ICDM)},
  pages={1335--1340},
  year={2022},
  organization={IEEE}
}

@article{zhang2023ricci,
  title={Ricci Curvature-Based Graph Sparsification for Continual Graph Representation Learning},
  author={Zhang, Xikun and Song, Dongjin and Tao, Dacheng},
  journal={IEEE Transactions on Neural Networks and Learning Systems},
  year={2023},
  publisher={IEEE}
}

@inproceedings{zhang2023continual,
  title={Continual learning on dynamic graphs via parameter isolation},
  author={Zhang, Peiyan and Yan, Yuchen and Li, Chaozhuo and Wang, Senzhang and Xie, Xing and Song, Guojie and Kim, Sunghun},
  booktitle={Proceedings of the 46th International ACM SIGIR Conference on Research and Development in Information Retrieval},
  pages={601--611},
  year={2023}
}

@article{zhang2022hierarchical,
  title={Hierarchical prototype networks for continual graph representation learning},
  author={Zhang, Xikun and Song, Dongjin and Tao, Dacheng},
  journal={IEEE Transactions on Pattern Analysis and Machine Intelligence},
  volume={45},
  number={4},
  pages={4622--4636},
  year={2022},
  publisher={IEEE}
}

@article{zhang2022cglb,
  title={Cglb: Benchmark tasks for continual graph learning},
  author={Zhang, Xikun and Song, Dongjin and Tao, Dacheng},
  journal={Advances in Neural Information Processing Systems},
  volume={35},
  pages={13006--13021},
  year={2022}
}

@article{mccallum2000automating,
  title={Automating the construction of internet portals with machine learning},
  author={McCallum, Andrew Kachites and Nigam, Kamal and Rennie, Jason and Seymore, Kristie},
  journal={Information Retrieval},
  volume={3},
  pages={127--163},
  year={2000},
  publisher={Springer}
}

@article{hu2020open,
  title={Open graph benchmark: Datasets for machine learning on graphs},
  author={Hu, Weihua and Fey, Matthias and Zitnik, Marinka and Dong, Yuxiao and Ren, Hongyu and Liu, Bowen and Catasta, Michele and Leskovec, Jure},
  journal={Advances in neural information processing systems},
  volume={33},
  pages={22118--22133},
  year={2020}
}

@article{hamilton2017representation,
  title={Representation learning on graphs: Methods and applications},
  author={Hamilton, William L and Ying, Rex and Leskovec, Jure},
  journal={arXiv preprint arXiv:1709.05584},
  year={2017}
}

@article{kirkpatrick2017overcoming,
  title={Overcoming catastrophic forgetting in neural networks},
  author={Kirkpatrick, James and Pascanu, Razvan and Rabinowitz, Neil and Veness, Joel and Desjardins, Guillaume and Rusu, Andrei A and Milan, Kieran and Quan, John and Ramalho, Tiago and Grabska-Barwinska, Agnieszka and others},
  journal={Proceedings of the national academy of sciences},
  volume={114},
  number={13},
  pages={3521--3526},
  year={2017},
  publisher={National Acad Sciences}
}

@article{li2017learning,
  title={Learning without forgetting},
  author={Li, Zhizhong and Hoiem, Derek},
  journal={IEEE transactions on pattern analysis and machine intelligence},
  volume={40},
  number={12},
  pages={2935--2947},
  year={2017},
  publisher={IEEE}
}

@article{lopez2017gradient,
  title={Gradient episodic memory for continual learning},
  author={Lopez-Paz, David and Ranzato, Marc'Aurelio},
  journal={Advances in neural information processing systems},
  volume={30},
  year={2017}
}

@inproceedings{aljundi2018memory,
  title={Memory aware synapses: Learning what (not) to forget},
  author={Aljundi, Rahaf and Babiloni, Francesca and Elhoseiny, Mohamed and Rohrbach, Marcus and Tuytelaars, Tinne},
  booktitle={Proceedings of the European conference on computer vision (ECCV)},
  pages={139--154},
  year={2018}
}

@article{niu2024graph,
  title={Graph Continual Learning with Debiased Lossless Memory Replay},
  author={Niu, Chaoxi and Pang, Guansong and Chen, Ling},
  journal={arXiv preprint arXiv:2404.10984},
  year={2024}
}

@inproceedings{wu2019simplifying,
  title={Simplifying graph convolutional networks},
  author={Wu, Felix and Souza, Amauri and Zhang, Tianyi and Fifty, Christopher and Yu, Tao and Weinberger, Kilian},
  booktitle={International conference on machine learning},
  pages={6861--6871},
  year={2019},
  organization={PMLR}
}

@inproceedings{sinha2015overview,
  title={An overview of microsoft academic service (mas) and applications},
  author={Sinha, Arnab and Shen, Zhihong and Song, Yang and Ma, Hao and Eide, Darrin and Hsu, Bo-June and Wang, Kuansan},
  booktitle={Proceedings of the 24th international conference on world wide web},
  pages={243--246},
  year={2015}
}

@article{tian2024continual,
  title={Continual Learning on Graphs: A Survey},
  author={Tian, Zonggui and Zhang, Du and Dai, Hong-Ning},
  journal={arXiv preprint arXiv:2402.06330},
  year={2024}
}

@article{zhang2024continual,
  title={Continual Learning on Graphs: Challenges, Solutions, and Opportunities},
  author={Zhang, Xikun and Song, Dongjin and Tao, Dacheng},
  journal={arXiv preprint arXiv:2402.11565},
  year={2024}
}

@article{febrinanto2023graph,
  title={Graph lifelong learning: A survey},
  author={Febrinanto, Falih Gozi and Xia, Feng and Moore, Kristen and Thapa, Chandra and Aggarwal, Charu},
  journal={IEEE Computational Intelligence Magazine},
  volume={18},
  number={1},
  pages={32--51},
  year={2023},
  publisher={IEEE}
}

@article{niu2024replay,
  title={Replay-and-forget-free graph class-incremental learning: A task profiling and prompting approach},
  author={Niu, Chaoxi and Pang, Guansong and Chen, Ling and Liu, Bing},
  journal={Advances in Neural Information Processing Systems},
  volume={37},
  pages={87978--88002},
  year={2024}
}

@inproceedings{zhao2019learning,
  title={On learning invariant representations for domain adaptation},
  author={Zhao, Han and Des Combes, Remi Tachet and Zhang, Kun and Gordon, Geoffrey},
  booktitle={International conference on machine learning},
  pages={7523--7532},
  year={2019},
  organization={PMLR}
}

@inproceedings{ha2017hypernetworks,
title={HyperNetworks},
author={David Ha and Andrew M. Dai and Quoc V. Le},
booktitle={International Conference on Learning Representations},
year={2017},
url={https://openreview.net/forum?id=rkpACe1lx}
}

@inproceedings{lin2021task,
  title={Task-adaptive neural process for user cold-start recommendation},
  author={Lin, Xixun and Wu, Jia and Zhou, Chuan and Pan, Shirui and Cao, Yanan and Wang, Bin},
  booktitle={Proceedings of the web conference 2021},
  pages={1306--1316},
  year={2021}
}

@article{przewikezlikowski2024hypermaml,
  title={Hypermaml: Few-shot adaptation of deep models with hypernetworks},
  author={Przewi{\k{e}}{\'z}likowski, Marcin and Przybysz, Przemys{\l}aw and Tabor, Jacek and Zi{\k{e}}ba, Maciej and Spurek, Przemys{\l}aw},
  journal={Neurocomputing},
  volume={598},
  pages={128179},
  year={2024},
  publisher={Elsevier}
}

@InProceedings{brockschmidt20a,
  title = 	 {{GNN}-{F}i{LM}: Graph Neural Networks with Feature-wise Linear Modulation},
  author =       {Brockschmidt, Marc},
  booktitle = 	 {Proceedings of the 37th International Conference on Machine Learning},
  pages = 	 {1144--1152},
  year = 	 {2020},
  volume = 	 {119},
  publisher =    {PMLR},
}

@inproceedings{kalofolias2016learn,
  title={How to learn a graph from smooth signals},
  author={Kalofolias, Vassilis},
  booktitle={Artificial intelligence and statistics},
  pages={920--929},
  year={2016},
  organization={PMLR}
}

@inproceedings{cao2023pre,
  title={When to Pre-Train Graph Neural Networks? From Data Generation Perspective!},
  author={Cao, Yuxuan and Xu, Jiarong and Yang, Carl and Wang, Jiaan and Zhang, Yunchao and Wang, Chunping and Chen, Lei and Yang, Yang},
  booktitle={SIGKDD},
  pages={142--153},
  year={2023}
}

@inproceedings{zhang2024topology,
  title={Topology-aware embedding memory for continual learning on expanding networks},
  author={Zhang, Xikun and Song, Dongjin and Chen, Yixin and Tao, Dacheng},
  booktitle={Proceedings of the 30th ACM SIGKDD Conference on Knowledge Discovery and Data Mining},
  pages={4326--4337},
  year={2024}
}

@article{hou2025sego,
  author  = {Hou, Yue and Zhu, He and Liu, Ruomei and Su, Yingke and Xia, Jinxiang and Wu, Junran and Xu, Ke},
  title   = {Structural Entropy Guided Unsupervised Graph Out-of-Distribution Detection},
  journal = {Proceedings of the AAAI Conference on Artificial Intelligence},
  year    = {2025},
  volume  = {39},
  number  = {16},
  pages   = {17258--17266},
  doi     = {10.1609/aaai.v39i16.33897}
}

@inproceedings{hou2025redout,
  author    = {Hou, Yue and Zhu, He and Liu, Ruomei and Su, Yingke and Wu, Junran and Xu, Ke},
  title     = {Redundancy-Aware Test-Time Graph Out-of-Distribution Detection},
  booktitle = {Advances in Neural Information Processing Systems},
  year      = {2025},
  volume    = {38},
  pages     = {119899--119942},
  doi       = {10.52202/085713-4004}
}

@article{hou2026baca,
  author  = {Hou, Yue and Liu, Ruomei and Su, Yingke and Wu, Junran and Xu, Ke},
  title   = {Graph Out-of-Distribution Detection via Test-Time Calibration with Dual Dynamic Dictionaries},
  journal = {Proceedings of the AAAI Conference on Artificial Intelligence},
  year    = {2026},
  volume  = {40},
  number  = {26},
  pages   = {21797--21804},
  doi     = {10.1609/aaai.v40i26.39331}
}

@inproceedings{hou2026emc,
  author    = {Hou, Yue and Liu, Ruomei and Su, Yingke and Wu, Junran and Xu, Ke},
  title     = {Efficient Memory Crystallization for Graph Learning under Non-Stationary Distribution Shifts},
  booktitle = {Advances in Neural Information Processing Systems},
  year      = {2026},
  url       = {https://arxiv.org/abs/2610.02795}
}

@inproceedings{wu2022sep,
  author    = {Wu, Junran and Chen, Xueyuan and Xu, Ke and Li, Shangzhe},
  title     = {Structural Entropy Guided Graph Hierarchical Pooling},
  booktitle = {Proceedings of the 39th International Conference on Machine Learning},
  year      = {2022},
  volume    = {162},
  series    = {Proceedings of Machine Learning Research},
  pages     = {24017--24030},
  publisher = {PMLR},
  url       = {https://proceedings.mlr.press/v162/wu22b.html}
}

@inproceedings{wu2023sega,
  author    = {Wu, Junran and Chen, Xueyuan and Shi, Bowen and Li, Shangzhe and Xu, Ke},
  title     = {{SEGA}: Structural Entropy Guided Anchor View for Graph Contrastive Learning},
  booktitle = {Proceedings of the 40th International Conference on Machine Learning},
  year      = {2023},
  volume    = {202},
  series    = {Proceedings of Machine Learning Research},
  pages     = {37293--37312},
  publisher = {PMLR},
  url       = {https://proceedings.mlr.press/v202/wu23a.html}
}

@inproceedings{wu2022graphclassification,
  author    = {Wu, Junran and Li, Shangzhe and Li, Jianhao and Pan, Yicheng and Xu, Ke},
  title     = {A Simple yet Effective Method for Graph Classification},
  booktitle = {Proceedings of the Thirty-First International Joint Conference on Artificial Intelligence},
  year      = {2022},
  pages     = {3580--3586},
  doi       = {10.24963/ijcai.2022/497}
}

@article{zhu2026generative,
  author  = {Zhu, Jiaqi and Fan, Yunfeng and Han, Geng and Shi, Xiang and Deng, Fang and Chen, Jie},
  title   = {Generative Anomaly Detection: A Comprehensive Review of Modeling Principles, Advances, and Future Opportunities},
  journal = {Artificial Intelligence Review},
  year    = {2026},
  volume  = {59},
  number  = {9},
  pages   = {193},
  doi     = {10.1007/s10462-026-11591-w}
}

@article{zhu2026dymeter,
  author  = {Zhu, Jiaqi and Cai, Shaofeng and Chen, Jie and Deng, Fang and Ooi, Beng Chin and Zhang, Wenqiao},
  title   = {Catching Every Ripple: Enhanced Anomaly Awareness via Dynamic Concept Adaptation},
  journal = {IEEE Transactions on Pattern Analysis and Machine Intelligence},
  year    = {2026},
  volume  = {48},
  number  = {8},
  pages   = {9930--9946},
  doi     = {10.1109/TPAMI.2026.3682661}
}

@inproceedings{zhu2024alfa,
  author    = {Zhu, Jiaqi and Cai, Shaofeng and Deng, Fang and Ooi, Beng Chin and Wu, Junran},
  title     = {Do {LLMs} Understand Visual Anomalies? Uncovering {LLM}'s Capabilities in Zero-shot Anomaly Detection},
  booktitle = {Proceedings of the 32nd ACM International Conference on Multimedia},
  year      = {2024},
  pages     = {48--57},
  doi       = {10.1145/3664647.3681190}
}

@article{zhu2023meter,
  author  = {Zhu, Jiaqi and Cai, Shaofeng and Deng, Fang and Ooi, Beng Chin and Zhang, Wenqiao},
  title   = {{METER}: A Dynamic Concept Adaptation Framework for Online Anomaly Detection},
  journal = {Proceedings of the VLDB Endowment},
  year    = {2023},
  volume  = {17},
  number  = {4},
  pages   = {794--807},
  doi     = {10.14778/3636218.3636233}
}

@article{wang2026icshl,
  author  = {Wang, Nan and Zhao, Xibin and Gao, Yue},
  title   = {Instance-Level Cost-Sensitive Hypergraph Learning With Quality-Aware Structure Judgement for Anomaly Detection},
  journal = {IEEE Transactions on Pattern Analysis and Machine Intelligence},
  year    = {2026},
  volume  = {48},
  number  = {10},
  pages   = {11357--11369},
  doi     = {10.1109/TPAMI.2026.3679048}
}

@inproceedings{liu2026sica,
  author    = {Liu, Yuanming and Xu, Fan and Zhao, Xibin and Wan, Hai and Wu, Junran and Wang, Nan and Liu, Jiqiang},
  title     = {Semantically Complementary Spectral Views Learning for Graph-Level Anomaly Detection},
  booktitle = {Advances in Neural Information Processing Systems},
  year      = {2026},
  url       = {https://neurips.cc/virtual/2026/poster/148656}
}

@article{yang2026gnnformer,
  author  = {Yang, Ning and Wang, Nan and Dong, Hairong and Liu, Jiqiang and Zhao, Xibin},
  title   = {{GNNFormer}: Capturing Local Interactions and Long-Term Global Dependencies for {APT} Detection in Provenance Graphs},
  journal = {Science China Information Sciences},
  year    = {2026},
  volume  = {69},
  number  = {7},
  pages   = {172305},
  doi     = {10.1007/s11432-025-4776-x}
}

@inproceedings{hou2025dictionary,
  author    = {Hou, Yue and Su, Yingke and Wu, Junran and Xu, Ke},
  title     = {Test-time Graph {OOD} Detection via Dynamic Dictionary Expansion and {OOD} Score Calibration},
  booktitle = {Proceedings of the 33rd ACM International Conference on Multimedia},
  year      = {2025},
  pages     = {8845--8853},
  doi       = {10.1145/3746027.3755741}
}

@inproceedings{wu2025ridge,
  author    = {Wu, Junran and Ooi, Beng Chin and Xu, Ke},
  title     = {Toward Robust Signed Graph Learning through Joint Input-Target Denoising},
  booktitle = {Proceedings of the 33rd ACM International Conference on Multimedia},
  year      = {2025},
  pages     = {8721--8729},
  doi       = {10.1145/3746027.3755645}
}

@article{liu2026hashgin,
  author  = {Liu, Yingke and Li, Shangzhe and Shi, Bowen and Wu, Junran},
  title   = {Uncovering Capabilities of Hash Function in Graph Classification},
  journal = {Pattern Recognition},
  year    = {2026},
  volume  = {175},
  pages   = {113034},
  doi     = {10.1016/j.patcog.2025.113034}
}

\appendix
\clearpage
\appendix
\setcounter{table}{0}
\setcounter{figure}{0}
\renewcommand{\thetable}{A.\arabic{table}}
\renewcommand{\thefigure}{A.\arabic{figure}}

\tableofcontents

\section{Notations}\label{sec:notation}

Table~\ref{tab:notation} summarizes the notations used most frequently in our work.

\begin{table}[htbp]
  \centering

\resizebox{\linewidth}{!}{
    \begin{tabular}{cl}
    \toprule
    \textbf{Notations} & \multicolumn{1}{c}{\textbf{Descriptions}} \\
    \midrule
$\mathcal{T} = \{G^t\}_{t=1}^T$ & Sequence of $T$ tasks (graphs) in GCIL \\
$G^{(t)} = \{\mathbf{A}^{(t)}, \mathbf{X}^{(t)}\}$ & Input graph of the $t$-th task \\
$\mathbf{A}^{(t)} \in \mathbb{R}^{N_t \times N_t}$ & Adjacency matrix of $G^{(t)}$ with $N_t$ nodes \\
$\mathbf{X}^{(t)} \in \mathbb{R}^{N_t \times d}$ & Node feature matrix of $G^{(t)}$ with $d$-dim features \\
$\hat{\mathbf{A}} = \tilde{\mathbf{D}}^{-\frac{1}{2}}\tilde{\mathbf{A}}\tilde{\mathbf{D}}^{-\frac{1}{2}}$ & Normalized adjacency matrix with self-loops \\
$\tilde{\mathbf{A}} = \mathbf{A} + \mathbf{I}$ & Adjacency with self-loops \\
$\tilde{\mathbf{D}}$ & Degree matrix of $\tilde{\mathbf{A}}$ \\
${\bf H} = \hat{\bf A}^K {\bf X}$ & Node embeddings after $K$-hop propagation \\
${\bf H}'$ & Aggregated task-signature representation \\
$\hat{\bf P}$ & Aggregation matrix for task signatures \\
$\mathbf{\Psi}$ & Learnable linear transformation matrix \\
${\bf Z} = {\bf H}\mathbf{\Psi}$ & Representation of the original graph \\
${\bf Z}' = {\bf H}'\mathbf{\Psi}$ & Representation of the task signature \\
$\mathcal{P}^{(t)}$ & Task signature of the $t$-th task \\
$\mathcal{B}=\{\mathcal{P}^1,\ldots,\mathcal{P}^T\}$ & Signature bank of all learned tasks \\
$\Lambda^t$ & Class-anchor list for the $t$-th task \\
$\mathbf{S}_i^t$ & Intra-task assignment weight vector of node $i$ \\
$\Delta_i^t = \mathbf{S}_i^t \Lambda^t$ & Dynamic refinement bias for node $i$ \\
$\bar{\mathbf{Z}}_i^t = \mathbf{Z}_i^t + \Delta_i^t$ & Refined representation of node $i$ \\
$\phi: G^{(t)} \to \mathbb R^d$ & Frozen pretrained GNN encoder \\
$\mathbf{\Theta}_t$ & Classifier parameters adapted for task $t$ \\
$\mathbf{\Theta}_{t-1}$ & Classifier parameters inherited from task $t{-}1$ \\
$\mathbf{\Theta}_t^\star$ & Independently trained classifier for task $t$ \\
$\tilde{\mathbf{\Theta}}_t$ & Task-specific classifier parameters synthesized for task $t$ \\
${\bf Z}^t$ & Task embedding derived from the task signature of task $t$ \\
$\hat{h}_{\mathbf{\Theta}}(G^{(t)})$ & Classifier with parameters $\mathbf{\Theta}$ \\
$\hat{h}_{t-1}$, $\hat{h}_t^\star$ & Classifiers from previous and independent training \\
$\epsilon^t(\hat{h})$ & Prediction risk on task $t$ \\
$d_{\mathcal{H}}(\cdot,\cdot)$ & $\mathcal{H}$-divergence between two distributions \\
$\ell_{\text{CE}}(\cdot)$ & Cross-entropy loss function \\
$y_i^t$, $\hat{y}_i^t$ & Ground-truth and predicted label of node $i$ in task $t$ \\
$\alpha, \beta, \tau$ & Hyperparameters of \ourmethod \\
    \bottomrule
    \end{tabular}%
}
\caption{Summary of notations and descriptions.}
\label{tab:notation}
\end{table}

\section{Related Work}
\subsection{Learning on Drifting Graph Streams}
Learning on drifting graph streams, often studied under the umbrella of graph continual learning, aims to integrate new knowledge into Graph Neural Networks (GNNs) while mitigating the loss of previously learned information~\cite{he2023dynamically,zhou2021overcoming,liu2021overcoming,sun2023self,wang2022lifelong,evolve,rakaraddi2022reinforced,zhangsigir23,perini2022learning,zhang2022sparsified,zhang2023ricci,zhang2023continual}. The literature is typically organized along two axes. The first axis concerns the \emph{type of drift}. Tasks may differ in their classes (Class-IL), in their identities provided at inference (Task-IL), or in their underlying domains (Domain-IL). The second axis concerns the \emph{mitigation strategy}. Regularization-based approaches penalize changes to parameters deemed important for previous tasks, with TWP~\cite{liu2021overcoming} preserving key parameters through both topological aggregation and loss optimization terms. Parameter-isolation approaches~\cite{zhangsigir23} allocate disjoint parameter subsets to different tasks to avoid interference. Replay-based approaches~\cite{zhou2021overcoming,zhang2022sparsified,zhang2023ricci,liu2023cat,niu2024graph} maintain an external memory buffer of task-related information for reuse during subsequent training. While these strategies offer partial relief, they tend to mitigate rather than eliminate forgetting, and they rarely exploit the regularities shared across successive tasks at the architectural level. In our work, we leverage task-oriented distribution matching to construct task signatures, incorporate class anchors with dynamic bias adjustment to strengthen within-task discrimination, and synthesize task-conditioned classifiers through a single shared hypernetwork rather than training one from scratch per task.

\subsection{Hypernetworks}
Hypernetworks~\cite{ha2017hypernetworks} are neural networks that synthesize the parameters of a target network instead of learning them directly. The paradigm has been instantiated across diverse settings, including cold-start recommendation~\cite{lin2021task}, image classification~\cite{przewikezlikowski2024hypermaml}, and graph neural networks~\cite{brockschmidt20a} where hypernetworks modulate aggregation weights in message passing. Beyond single-task settings, hypernetworks have shown advantages in multi-task and transfer learning by enabling soft weight sharing across tasks. They also support data-adaptive modeling by tailoring the target network's weights to each input, while requiring fewer parameters than conventional networks. In this paper, we adopt a single hypernetwork to synthesize task-conditioned predictors on the fly, with substantially fewer trainable parameters compared to training all predictors from scratch.

\section{Algorithm}\label{sec:algorithm}
Algorithm~\ref{algo-1} summarizes the overall optimization process of \ourmethod.

\IncMargin{1.3em}
\begin{algorithm}[ht]
    \caption{Continual Adaptation with Task Signatures and Class Anchors.}
    \label{algo-1}
    \KwIn{Sequence of task graphs $G^t = \{\mathbf{A}^{(t)}, \mathbf{X}^{(t)}\}_{t=1}^{T}$; \\
    Pre-trained GNN encoder $\phi$ with frozen parameters; \\
    Hypernetwork with parameters $\mathbf{\Theta}_0$}
    \KwOut{Adapted classifiers $\{\mathbf{\Theta}_t\}_{t=1}^T$}
    Initialize model with $\mathbf{\Theta}_0$;\\
    Initialize signature bank $\mathcal{B} \gets \emptyset$;\\
    \For{$t = 1$ to $T$}{
        // \textit{Task-Signature Construction}\\
        Propagate features: $\mathbf{H}^{(t)} \gets \hat{\mathbf{A}}^{K}\mathbf{X}^{(t)}$;\\
        Aggregate task-level features: $\mathbf{H}'^{(t)} \gets \texttt{Pooling}(\mathbf{H}^{(t)})$;\\
        Define task signature $\mathcal{P}^{(t)} \gets \mathbf{H}'^{(t)}$;\\
        Update signature bank $\mathcal{B} \gets \mathcal{B} \cup \{\mathcal{P}^{(t)}\}$;\\
        // \textit{Class-Anchor Refinement}\\
        \For{each node $i$ in $G^{(t)}$}{
Compute assignment weights: $\mathbf{S}_i^t \gets \texttt{Softmax}(\psi(\mathbf{X}_i^t))$;

Compute dynamic bias: $\Delta_i^t \gets \mathbf{S}_i^t \Lambda^t$;

Refine representation: $\bar{\mathbf{Z}}_i^t \gets \mathbf{Z}_i^t + \Delta_i^t$;
        }
        // \textit{Hypernetwork-Based Adaptation}\\
        Generate task-specific classifier: 
        $\tilde{\mathbf{\Theta}}_t \gets \text{Hyper}({\bf Z}^t, \mathbf{\Theta}_{t-1})$;\\
        Compute cross-entropy loss: 
        $\mathcal{L}_t \gets \mathbb{E}_{G^t} \ell_{\text{CE}}(\hat{y}_i^t, y_i^t)$;\\
        Update hypernetwork parameters via gradient descent: 
        $\mathbf{\Theta}_{t-1} \rightarrow \mathbf{\Theta}_t$;
    }
    \Return $\{\mathbf{\Theta}_t\}_{t=1}^T$
\end{algorithm}
\DecMargin{1.3em}

\subsection{Complexity Analysis}

We analyze the time complexity of \ourmethod\ through three main components:

\begin{itemize}  [leftmargin=1.5em]
    \item \textbf{Task-Signature Construction}: 
    $ \mathcal{O}((|A^t|F + NdF + Nd)E_1) $, 
    where $|A^t|$ is the number of edges, $N$ is the number of nodes, $F$ is the input feature dimension, $d$ is the hidden dimension, and $E_1$ is the number of propagation epochs. 

    \item \textbf{Class-Anchor Refinement}: 
    $ \mathcal{O}((Nd^2 + Nd)E_2) $, 
    where $E_2$ is the number of training epochs for refining class anchors.

    \item \textbf{Hypernetwork-Based Adaptation}: 
    $ \mathcal{O}((dC + d^2)E_3) $, 
    where $C$ is the number of classes and $E_3$ is the number of adaptation epochs for the hypernetwork.
\end{itemize}

\noindent Therefore, the overall time complexity across $T$ tasks in GCIL is
$\mathcal{O}\Big((|A^1|F + NdF + Nd)E_1 + \sum_{t=1}^T \big[(|A^t|F + NdF + Nd)E_1 + (Nd^2 + Nd)E_2 + (dC + d^2)E_3 \big]\Big)$.

\subsection{Parameter Efficiency Analysis} \label{ap:para-effi}

In this subsection, we compare the conventional ``one-classifier-per-task'' strategy with our hypernetwork-based approach. We explicitly quantify the number of trainable parameters required during continual adaptation and show that \ourmethod is more parameter-efficient.

\paragraph{TPP Baseline: One Classifier per Task.}
In the baseline setting, each task $t$ is equipped with an independent linear classifier head:
$h^{(t)}(x) = \mathbf{W}^{(t)} x + \mathbf{b}^{(t)}$,
where $\mathbf{W}^{(t)} \in \mathbb{R}^{C \times d}$ and $\mathbf{b}^{(t)} \in \mathbb{R}^{C}$.  
The number of parameters per task is therefore
$P_{\text{head}} = dC + C = (d+1)C$.
Since the classifiers are not shared across tasks, the overall number of parameters that need to be trained and stored grows linearly with the number of tasks $T$:
$P_{\text{baseline,total}} = T(dC+C)$.

\paragraph{\ourmethod: Hypernetwork-based Classifier Generation.}
Our hypernetwork consists of two linear layers:
$\text{Linear}(e \!\to\! h)\;\to\; \text{ReLU} \;\to\; \text{Linear}(h \!\to\! (dC+C))$,
where $e$ is the task embedding dimension, $h$ is the hidden dimension of the hypernetwork, and $(dC+C)$ is the dimension required to generate both $\mathbf{W}$ and $\mathbf{b}$. Importantly, the second layer is \emph{frozen}, so only the first layer is updated across tasks. Thus, the number of trainable parameters per task is
$P_{\text{hyper,train}} = eh + h = (e+1)h$.
The frozen second layer contributes a constant storage cost of $
P_{\text{frozen}} = h(dC+C) + (dC+C)$,
which does not increase with the number of tasks $T$.

If task embeddings are learnable, each task adds an additional $e$ parameters, yielding a per-task cost of $(e+1)h + e$. However, this remains significantly smaller than $(d+1)C$ when $e,h \ll d,C$.

\textbf{Concrete Comparison.}
To make the savings concrete, consider a typical GCIL setup with hidden dimension $d=256$, number of classes per task $C=10$, task embedding dimension $e=32$, and hypernetwork hidden dimension $h=64$.  
Baseline (per-task classifier head): $P_{\text{head}} = (256+1)\times 10 = 2{,}570$, while \ourmethod (hypernetwork per-task trainable parameters) uses
$P_{\text{hyper,train}} = (32+1)\times 64 = 2{,}112$.
Thus, even with a moderate hypernetwork size, our per-task trainable parameter count is already smaller than that of a single classifier head. Moreover, across $T=50$ tasks, the baseline requires training and storing $50 \times 2{,}570 = 128{,}500$ task-specific parameters, whereas \ourmethod updates the same $2{,}112$ parameters across all tasks (plus optional lightweight embeddings of size $32$ per task). The frozen second layer remains constant and independent of $T$.  

Compared with a baseline that trains and stores a separate classifier head for each task, our hypernetwork-based approach is substantially more parameter-efficient. The total number of trainable parameters in our framework does not grow linearly with the number of tasks, but remains nearly constant (or increases only slowly with lightweight embeddings). This design supports continual learning with far fewer trainable parameters while still adapting effectively to new tasks.

\section{Theoretical Justification}


\subsection{Proof of Task-Oriented Distribution Matching} \label{apsec-dis-match}

For the proof, we introduce an auxiliary task-signature graph corresponding to $G^{(t)}$, denoted by $\tilde{G}^{(t)} = \{ {\bf A}', {\bf X}' \}$.  
This auxiliary graph is used only for analysis: its pooled representation coincides with the task signature used in the main text. We then reformulate a task-signature-oriented distribution-matching objective between the representations of the original graph and this auxiliary signature graph.

\begin{proposition}
\label{ap-prop:4.1}
After multi-hop propagation, let ${\bf Z} = {\bf H} \mathbf{\Psi} = {\hat{\bf A}}^{K} {\bf X} \mathbf{\Psi}$ and ${\bf Z}' = {\bf H}' \mathbf{\Psi} = {\hat{\bf A}}'^{K} {\bf X}' \mathbf{\Psi}$ be the representations of the original graph $G^{(t)}$ and its auxiliary signature graph $\tilde{G}^{(t)}$, respectively.  
To directly align the input-domain distribution with that of its task signature, the discrepancy between the propagated features should be minimized as
\begin{equation}
\min_{\tilde{G}^{(t)}} {\mathop{\mathbb{E}}_{{\mathbf{\Psi} } \sim \Phi}} \left \| {\bf P}'{\bf{H}}'{\mathbf{\Psi}}- {\bf P}{\bf{H}}{\mathbf{\Psi}} \right \|^{2}.
\end{equation}
\end{proposition}

\noindent \textbf{Remark.} The objective admits the upper bound
\begin{equation}
\label{eq_simDM2}
\begin{aligned}
&{\mathop{\mathbb{E}}_{{\mathbf{\Psi}} \sim \Phi}} \left \| {\bf{H}}'{\mathbf{\Psi}}- \hat{\bf P}{\bf{H}}{\mathbf{\Psi}} \right \|^{2}  \leq {\mathop{\mathbb{E}}_{{\mathbf{\Psi} } \sim \Phi}} \left \| {\bf{H}}'- \hat{\bf P}{\bf{H}} \right \|^{2} \left \| {\mathbf{\Psi}}  \right \|^{2}.  \\
\end{aligned}
\end{equation}
where ${\mathbf{\Psi} }$ is the learnable weight matrix used to transform the $K$-th order propagated features ${\bf{H}}'$ and ${\bf{H}}$. 
${\hat{\bf{A}}'} = {\tilde{\bf{D}}}'^{\frac{1}{2}}{\tilde{\bf{A}}}'{\tilde{\bf{D}}}'^{\frac{1}{2}}$ and ${\hat{\bf{A}}}={\tilde{\bf{D}}}^{\frac{1}{2}}{\tilde{\bf{A}}}{\tilde{\bf{D}}}^{\frac{1}{2}}$ represent the symmetric normalized adjacency matrices, where ${\tilde{\bf{A}}'}$ and ${\tilde{\bf{A}}}$ are adjacency matrices with self-loops.  ${\tilde{\bf{D}}'}$ and ${\tilde{\bf{D}}}$ are degree matrices for ${\tilde{\bf{A}}'}$ and ${\tilde{\bf{A}}}$, respectively.
Since $\mathbf{\Psi}$ is independent of both $\tilde{G}^{(t)}$ and $\hat{\bf P}$, the upper bound is minimized by
\vspace{-1mm}
\begin{equation}
\arg\min_{\tilde{G}^{(t)}, \hat{\bf P}} \left\| {\bf H}' - \hat{\bf P} {\bf H} \right\|^{2}.
\end{equation}

According to Proposition~\ref{ap-prop:4.1}, we expect a symmetric encoding procedure between the original ${G}^{(t)}$ and its auxiliary task-signature graph $\tilde{G}^{(t)}$. We therefore construct $\bf{A}'$ and ${\bf X}'$ to satisfy ${\hat{\bf{A}}}'^{K}{\bf{X}'} = {\bf{H}'}$. To do so, we use the predefined graph structure and compute ${\bf X}'$ in closed form. 
Specifically, we construct the structure via a similarity-based thresholding scheme:
\begin{equation}
\label{eq_adj}
{\bf A}'_{i,j} = 
\begin{cases}
1 & \text{if } \cos({\bf H}'_i, {\bf H}'_j) > \tau, \\
0 & \text{otherwise},
\end{cases}
\end{equation}
where $\cos(\cdot, \cdot)$ measures cosine similarity and $\tau$ is the hyperparameter for graph sparsification. To ensure that generated features vary smoothly across connected nodes, we introduce the Dirichlet energy constraint~\cite{kalofolias2016learn} in the feature-reconstruction loss. The optimization objective for ${\bf X}'$ is then formulated as
\begin{equation}
\arg\min_{{\bf X}'} \left\| {\hat{\bf A}}'^K {\bf X}' - {\bf H}' \right\|^2 + \alpha \operatorname{tr}({\bf X}'^\top {\bf L}' {\bf X}'),
\label{eq_feat}
\end{equation}
where ${\bf L}' = {\bf D}' - {\bf A}'$ is the Laplacian matrix, $\textbf{D}'$ is the degree matrix, and $\alpha$ controls the smoothness strength.


\begin{proposition}
\label{prop-4.2}
Assume that $\tilde{G}^{(t)} = \{ {\bf A}', {\bf X}' \}$ is the auxiliary task-signature graph of the input sample. Then the closed-form solution of ~\eqref{eq_feat} is ${\bf X}'=({\bf Q}^{\top}{\bf Q}+\alpha {\bf L}')^{-1}{\bf Q}^{\top}{\bf H}'$, where ${\bf Q} = \hat{\bf{A}}'^{K}$.
\end{proposition}


\begin{proof}
Let us denote the objective in ~\eqref{eq_feat} by  
$\mathcal{I} = \left\| {\hat{\bf A}}'^K {\bf X}' - {\bf H}' \right\|^2 + \alpha \operatorname{tr}({\bf X}'^\top {\bf L}' {\bf X}')$.  
To solve the optimization problem in ~\eqref{eq_feat}, we compute the first- and second-order derivatives of $\mathcal{I}$ with respect to ${\bf X}'$:

\begin{equation}
\begin{aligned}
\frac{\partial \mathcal{I}}{\partial {\bf X}'} &= 2{\bf Q}^{\top}({\bf Q}{\bf X}' - {\bf H}') + \alpha ({\bf L}' + {\bf L}'^{\top}){\bf X}' \\
&= 2({\bf Q}^{\top}{\bf Q} + \alpha {\bf L}'){\bf X}' - 2{\bf Q}^{\top}{\bf H}',\\
\frac{\partial^2 \mathcal{I}}{\partial {\bf X}'^2} &= 2({\bf Q}^{\top}{\bf Q} + \alpha {\bf L}').
\end{aligned}
\end{equation}

By the definition of ${\bf A}'$ in ~\eqref{eq_adj}, both ${\bf L}'$ and ${\bf Q}$ are positive semi-definite matrices. Therefore, the second-order derivative $\frac{\partial^2 \mathcal{I}}{\partial {\bf X}'^2}$ is positive semi-definite, and the objective function $\mathcal{I}$ is convex. The stationary point obtained from the first-order derivative is thus unique. Setting the gradient to zero yields the closed-form solution
\begin{equation}
{\bf X}' = ({\bf Q}^{\top}{\bf Q} + \alpha {\bf L}')^{-1} {\bf Q}^{\top} {\bf H}',
\end{equation}
where ${\bf Q} = \hat{\bf A}'^{K}$.
\end{proof}

Specifically, when the task signature is represented as a single vector, $\tilde{G}^{(t)}$ contains only one node, in which case ${\bf X}'={\bf H}'$ is the closed-form feature solution.



\subsection{Proof of Theorem~\ref{ap-thm:affine_equiv}} \label{ap-hyper1}

We denote the frozen pretrained GNN encoder as a fixed feature extractor 
$\phi:G^{(t)} \to \mathbb R^d$.  
For the $t$-th task, the continually adapted hypernetwork parameters are given by 
$\tilde{\mathbf{\Theta}}_t=\mathcal A_t(\mathbf{\Theta}_{t-1})$ or 
$\tilde{\mathbf{\Theta}}_t=\text{Hyper}({\bf Z}^{t},\mathbf{\Theta}_{t-1})$, 
where $\mathcal A_t(\cdot)$ denotes the adaptation operator on task $t$, 
$\text{Hyper}(\cdot,\cdot)$ denotes the hypernetwork, and ${\bf Z}^{t}$ is the task embedding.  
A task-specific classification head is parameterized by $\mathbf{\Theta}\in\mathbb R^d$, with prediction function (classification head) defined as $\hat h_{\mathbf{\Theta}}(G^{(t)})=\langle \mathbf{\Theta},\phi(G^{(t)})\rangle$.
The head from the $(t-1)$-th task is denoted by $\mathbf{\Theta}_{t-1}$, with shorthand $\hat h_{t-1}(x)=\hat h_{\mathbf{\Theta}_{t-1}}(x)$.  
The independently trained head on task $t$ is denoted by $\mathbf{\Theta}_t^\star$, with $\hat h_t^\star(x)=\hat h_{\mathbf{\Theta}_t^\star}(x)$.  
By Theorem~\ref{ap-thm:affine_equiv}, we establish a necessary and sufficient equivalence between hypernetwork parameters with cross-task knowledge transfer and the classification-head parameter space.

\begin{theorem}[Necessary and Sufficient Equivalence in Parameter Space]
\label{ap-thm:affine_equiv}
Suppose the classification head is linear, i.e., 
$\hat h_{\mathbf{\Theta}}(x)=\langle\mathbf{\Theta},\phi(x)\rangle$.  
Then the following statements are equivalent:
\begin{enumerate}[leftmargin=1.5em]
\item \label{itm:func}
There exist scalars $w_{t-1},w_t$ (depending on task $t$) such that for all $x$,
\begin{equation}
\hat h_{\tilde{\mathbf{\Theta}}_t}(x)=w_{t-1}\,\hat h_{t-1}(x)+w_t\,\hat h_t^\star(x).
\label{ap-eq:aff-eq-func}
\end{equation}
\item \label{itm:param}
There exist scalars $w_{t-1},w_t$ (depending on task $t$) such that
\begin{equation}
\tilde{\mathbf{\Theta}}_t =\mathcal A_t(\mathbf{\Theta}_{t-1}) =w_{t-1}\,\mathbf{\Theta}_{t-1}+w_t\,\mathbf{\Theta}_t^\star.
\label{ap-eq:aff-eq-param}
\end{equation}
\end{enumerate}
Moreover, if $\{\phi(x)\}$ spans $\mathbb R^d$, then statement~\ref{itm:func} implies statement~\ref{itm:param}; conversely, statement~\ref{itm:param} always implies statement~\ref{itm:func}.
\end{theorem}

\begin{proof}
(\ref{itm:param}$\Rightarrow$\ref{itm:func})  
By linearity we have
\begin{equation}
\hat h_{\tilde{\mathbf{\Theta}}_t}(x)
=\langle w_{t-1}\mathbf{\Theta}_{t-1}+w_t\mathbf{\Theta}_t^\star,\phi(x)\rangle
=w_{t-1}\hat h_{t-1}(x)+w_t\hat h_t^\star(x).
\end{equation}

(\ref{itm:func}$\Rightarrow$\ref{itm:param})  
Assume that for all $x$,
\begin{equation}
\langle \tilde{\mathbf{\Theta}}_t,\phi(x)\rangle
=\langle w_{t-1}\mathbf{\Theta}_{t-1}+w_t\mathbf{\Theta}_t^\star,\phi(x)\rangle.
\end{equation}
Let $\mathbf{v}=\tilde{\mathbf{\Theta}}_t-(w_{t-1}\mathbf{\Theta}_{t-1}+w_t\mathbf{\Theta}_t^\star)$.  
Then $\langle \mathbf{v},\phi(x)\rangle=0$ for all $x$.  
If $\{\phi(x)\}$ spans $\mathbb R^d$, this implies that $\mathbf{v}$ is orthogonal to every vector in $\mathbb R^d$, hence $\mathbf{v}=\mathbf{0}$.  
Therefore, \eqref{ap-eq:aff-eq-param} holds.
\end{proof}

\textbf{Remark.}  
Theorem~\ref{ap-thm:affine_equiv} provides a necessary and sufficient condition: when the adapted hypernetwork output $\tilde{\mathbf{\Theta}}_t$ lies in the affine span $\text{Aff}\{\mathbf{\Theta}_{t-1},\mathbf{\Theta}_t^\star\}$, the functional behavior is exactly equivalent to the interpolation in \eqref{ap-eq:aff-eq-func}. Conversely, if functional interpolation holds globally, the parameters must form an affine combination. In other words, the adapted $\tilde{\mathbf{\Theta}}_t$ is equivalent to a classification head that transfers cross-task knowledge.


Lemma~\ref{lem:one-step} gives a closed-form example of an adaptation operator with interpretable weights:

\begin{lemma}[Affine Form of One Gradient Step and One Proximal Step]
\label{lem:one-step}
Let the squared loss for task $t$ be 
$\mathcal L_t(\mathbf{\Theta})=\tfrac12\|\Phi_t\mathbf{\Theta}-y_t\|_2^2$, 
where $\Phi_t=[\phi(x_i)^\top]_i$. Then:
\begin{enumerate}[leftmargin=1.5em]
\item (One gradient step) Starting from $\mathbf{\Theta}_{t-1}$ with learning rate $\eta>0$:
\begin{equation}
\begin{aligned}
\tilde{\mathbf{\Theta}}_t
&=\mathbf{\Theta}_{t-1}-\eta\,\nabla \mathcal L_t(\mathbf{\Theta}_{t-1})\\
&=\bigl(I-\eta\,\Phi_t^\top\Phi_t\bigr)\mathbf{\Theta}_{t-1}+\eta\,\Phi_t^\top y_t.
\label{ap-eq:gd-one-step}
\end{aligned}
\end{equation}
\item (One proximal step) Minimizing
$\min_{\mathbf{\Theta}}\; \mathcal L_t(\mathbf{\Theta})+\tfrac\lambda2\|\mathbf{\Theta}-\mathbf{\Theta}_{t-1}\|_2^2$
yields the closed-form solution
\begin{equation}
\tilde{\mathbf{\Theta}}_t
=\bigl(\Phi_t^\top\Phi_t+\lambda I\bigr)^{-1}\bigl(\Phi_t^\top y_t+\lambda \mathbf{\Theta}_{t-1}\bigr).
\label{ap-eq:prox-solution}
\end{equation}
\end{enumerate}
If the whitening condition $\Phi_t^\top\Phi_t=\alpha_t I$ holds, and the least-squares solution is 
\begin{equation}
\mathbf{\Theta}_t^\star=(\Phi_t^\top\Phi_t)^{-1}\Phi_t^\top y_t=\alpha_t^{-1}\Phi_t^\top y_t, 
\end{equation}
then \eqref{ap-eq:gd-one-step} and \eqref{ap-eq:prox-solution} respectively reduce to
\begin{equation}
\begin{aligned}
\tilde{\mathbf{\Theta}}_t=(1-\eta\alpha_t)\,\mathbf{\Theta}_{t-1}+(\eta\alpha_t)\,\mathbf{\Theta}_t^\star,
\\
\tilde{\mathbf{\Theta}}_t=\tfrac{\lambda}{\alpha_t+\lambda}\,\mathbf{\Theta}_{t-1}+\tfrac{\alpha_t}{\alpha_t+\lambda}\,\mathbf{\Theta}_t^\star.
\label{ap-eq:weights-closed}
\end{aligned}
\end{equation}
\end{lemma}

\begin{proof}
For \eqref{ap-eq:gd-one-step}: since 
$\nabla \mathcal L_t(\mathbf{\Theta})=\Phi_t^\top(\Phi_t\mathbf{\Theta}-y_t)$, 
one gradient descent step at $\mathbf{\Theta}_{t-1}$ yields the result.

For \eqref{ap-eq:prox-solution}: the optimization objective is a strictly convex quadratic function. 
Setting the gradient to zero gives
\begin{equation}
\Phi_t^\top(\Phi_t\tilde{\mathbf{\Theta}}_t-y_t)+\lambda(\tilde{\mathbf{\Theta}}_t-\mathbf{\Theta}_{t-1})=\mathbf{0}.
\end{equation}
Rearranging yields 
$(\Phi_t^\top\Phi_t+\lambda I)\tilde{\mathbf{\Theta}}_t=\Phi_t^\top y_t+\lambda \mathbf{\Theta}_{t-1}$, 
from which \eqref{ap-eq:prox-solution} follows.
Under the whitening condition, substituting 
$\mathbf{\Theta}_t^\star=\alpha_t^{-1}\Phi_t^\top y_t$ into 
\eqref{ap-eq:gd-one-step} and \eqref{ap-eq:prox-solution} yields \eqref{ap-eq:weights-closed}.
\end{proof}

By Theorem~\ref{ap-thm:affine_equiv} together with \eqref{ap-eq:weights-closed}, we conclude that under the linear-head and whitening assumptions, both one gradient step and one proximal adaptation are exactly equivalent to functional interpolation, with weights determined by $(\eta,\alpha_t)$ or $(\lambda,\alpha_t)$.

{\noindent \textbf{Analysis of our hypernetwork architecture.} The hypernetwork is designed for parameter efficiency and controlled knowledge transfer across tasks. Only the first linear layer is trainable, whereas the second is fixed. This structure matches the mathematical properties analyzed above: the trainable layer captures shared transferable components, while the fixed layer keeps the classifier in a stable parameter space, which is important for rehearsal-free continual learning.}




\subsection{Proof of Theorem~\ref{ap-thm:first-order}} \label{ap-hyper2}

If we relax the restriction on the classification head and allow it to be nonlinear, we assume only that $\hat h_\theta(x)$ is differentiable with respect to $\theta$ and has bounded second derivatives.

\begin{theorem}[First-Order Equivalence and Second-Order Remainder Bound]
\label{ap-thm:first-order}
Suppose that for all $x$, the prediction function $\hat h_{\mathbf{\Theta}}(x)$ 
is twice differentiable with respect to $\mathbf{\Theta}$.  
Let $J_{t-1}(x)=\nabla_{\mathbf{\Theta}} \hat h_{\mathbf{\Theta}}(x)\!\big|_{\mathbf{\Theta}_{t-1}}\in\mathbb R^d$ denote the Jacobian evaluated at $\mathbf{\Theta}_{t-1}$, 
and let $H_\xi(x)$ be the Hessian at some intermediate point $\xi$ on the segment between 
$\mathbf{\Theta}_{t-1}$ and $\mathbf{\Theta}_t^\star$.  
Assume that the spectral norm of the Hessian is bounded: $\|H_\xi(x)\|_2\le M_x$ for all $x$.  
Define the parameter difference $\Delta_t=\mathbf{\Theta}_t^\star-\mathbf{\Theta}_{t-1}$, 
and for any $a\in[0,1]$, we set
\begin{equation} \label{ap-eq:theta-a}
\tilde{\mathbf{\Theta}}_t=\mathbf{\Theta}_{t-1}+a\,\Delta_t.
\end{equation}
Then for all $x$, the prediction at the adapted parameter $\tilde{\mathbf{\Theta}}_t$ can be decomposed as
\begin{equation}
\begin{aligned}
\hat h_{\tilde{\mathbf{\Theta}}_t}(x)&=(1-a)\,\hat h_{t-1}(x)+a\,\hat h_t^\star(x)+\mathcal{R}_t(x), \\
|\mathcal{R}_t(x)|&\le \tfrac12\,M_x\,a(1-a)\,\|\Delta_t\|_2^2,
\label{ap-eq:first-order}
\end{aligned}
\end{equation}
where the remainder term $\mathcal{R}_t(x)$ arises from the second-order expansion.
In particular, when the classification head is linear, $M_x=0$, the remainder vanishes, 
and the equality reduces to an exact interpolation between $\hat h_{t-1}$ and $\hat h_t^\star$.
\end{theorem}

\begin{proof}
Apply a second-order Taylor expansion around $\mathbf{\Theta}_{t-1}$:
\begin{equation}
\begin{aligned}
\hat h_{\mathbf{\Theta}_{t-1}+a\Delta_t}(x)
=\hat h_{t-1}(x)&+a\,\langle J_{t-1}(x),\Delta_t\rangle\\&+
\tfrac12 a^2\,\Delta_t^\top H_{\xi_a}(x)\Delta_t,
\end{aligned}
\end{equation}
where $J_{t-1}(x)=\nabla_{\mathbf{\Theta}}\hat h_{\mathbf{\Theta}}(x)\big|_{\mathbf{\Theta}_{t-1}}$, 
and $H_{\xi_a}(x)$ is the Hessian at some point along the segment.  
Similarly,
\begin{equation}
\begin{aligned}
\hat h_t^\star(x)&=\hat h_{\mathbf{\Theta}_{t-1}+\Delta_t}(x)\\
&=\hat h_{t-1}(x)+\langle J_{t-1}(x),\Delta_t\rangle+\tfrac12\,\Delta_t^\top H_{\xi_1}(x)\Delta_t.
\end{aligned}
\end{equation}
Eliminating the first-order terms yields
\begin{equation}
\begin{aligned}
\hat h_{\mathbf{\Theta}_{t-1}+a\Delta_t}(x)
=&(1-a)\hat h_{t-1}(x)+a\hat h_t^\star(x)
\\&+\tfrac12\Big(a^2 H_{\xi_a}(x)-a H_{\xi_1}(x)\Big)\!:\!(\Delta_t\Delta_t^\top).
\end{aligned}
\end{equation}
Taking the spectral norm bound of the last term, and noting that $a^2-a=-a(1-a)$, gives
\begin{equation}
\begin{aligned}
|\mathcal{R}_t(x)|&\le \tfrac12\,a(1-a)\,\|\Delta_t\|_2^2 \,
\max\{\|H_{\xi_a}(x)\|_2,\|H_{\xi_1}(x)\|_2\}
\\&\le \tfrac12\,M_x\,a(1-a)\,\|\Delta_t\|_2^2.
\end{aligned}
\end{equation}
\end{proof}

{\noindent\textbf{Further Analysis.}
Theorem~\ref{ap-thm:first-order} shows that changes in the generated classifier are bounded by changes in the task embedding. The fixed second linear layer provides this stability by acting as a contraction map. This motivates freezing the second layer, which keeps classifier parameters stable across tasks and prevents uncontrolled drift.}

Let the loss be $\ell(y,\hat h(x))$, convex in its second argument and $\rho$-Lipschitz.  
Define the expected risk $\epsilon_t(\hat h)=\mathbb E_{(x,y)\sim\mathcal D_t}[\ell(y,\hat h(x))]$.  

Let
\begin{equation}
\hat h_a(x)=(1-a)\hat h_{t-1}(x)+a\hat h_t^\star(x),
\quad
\tilde h(x)=\hat h_{\tilde{\mathbf{\Theta}}_t}(x),
\end{equation}
where $\tilde{\mathbf{\Theta}}_t$ is given by \eqref{ap-eq:theta-a}.  
The transfer from interpolation to a risk bound is stated in Theorem~\ref{ap-thm:risk-transfer}.

\subsection{Proof of Theorem~\ref{ap-thm:risk-transfer}} \label{ap-hyper3}

\begin{theorem}[Risk Transfer Bound from Interpolation to Adaptation]
\label{ap-thm:risk-transfer}
Under the conditions of Theorem \ref{ap-thm:first-order}, for any $a\in[0,1]$, we have
\begin{equation}
\epsilon_t(\tilde h)
\le
(1-a)\,\epsilon_t(\hat h_{t-1})
+a\,\epsilon_t(\hat h_t^\star)
+\rho\,\mathbb E_{x\sim\mathcal D_t}\big[|\mathcal{R}_t(x)|\big],
\label{ap-eq:risk-transfer}
\end{equation}
where $\mathcal{R}_t(x)$ is given in \eqref{ap-eq:first-order}.  
When the head is linear, $\mathcal{R}_t(x)=0$, and \eqref{ap-eq:risk-transfer} reduces to a strict convex combination bound.
\end{theorem}

\begin{proof}
By convexity, 
\begin{equation}
\ell\big(y,\hat h_a(x)\big)\le (1-a)\ell\big(y,\hat h_{t-1}(x)\big)+a\,\ell\big(y,\hat h_t^\star(x)\big).
\end{equation}
By Lipschitz continuity, 
\begin{equation}
\ell\big(y,\tilde h(x)\big)\le \ell\big(y,\hat h_a(x)\big)+\rho\,|\tilde h(x)-\hat h_a(x)|.
\end{equation}
By Theorem \ref{ap-thm:first-order}, $\tilde h(x)-\hat h_a(x)=\mathcal{R}_t(x)$.  
Taking expectations yields \eqref{ap-eq:risk-transfer}.
\end{proof}

\noindent \textbf{Remark.}  
By Theorem~\ref{ap-thm:affine_equiv} and Theorem~\ref{ap-thm:first-order}, if the hypernetwork-generated parameters satisfy the form $\tilde{\mathbf{\Theta}}_t \doteq (1-a)\,\mathbf{\Theta}_{t-1}+a\,\mathbf{\Theta}_t^\star$ (equality for linear heads and a first-order approximation for general nonlinear heads), then at the functional level the model is equivalent to interpolating between task-specific heads. This shows that \textbf{hypernetwork-based adaptation with cross-task knowledge sharing is effectively equivalent to transferring classification-head capability across tasks}, 
with risk behavior controlled by \eqref{ap-eq:risk-transfer}.

{\noindent\textbf{Further Analysis.}
Theorem~\ref{ap-thm:risk-transfer} shows that the affine combination induced by the hypernetwork yields a structured transfer term between tasks, determined by the shared space and embedding geometry. This motivates our choice of a low-dimensional task embedding and a single shared trainable layer, which together control the extent of cross-task influence and limit interference.}

\subsection{Proof of Error Upper Bounds} \label{ap:proof-bounds}

\begin{definition}[Classification error]
The classification error of the function $\hat{h}$ under task $\mathcal{D}_i$ is defined as
\begin{equation}
\epsilon_i(\hat{h}) = \mathbb{E}_{X \sim \mathcal{D}_i}  |\hat{h}(X) - h(X)| .
\end{equation}
For binary classification functions $h$ and $\hat{h}$, we have:
\begin{equation}
\begin{aligned}
\epsilon_i(\hat{h}) = \epsilon_i(\hat{h}, h) &= \mathbb{E}_{X \sim \mathcal{D}_i}  |\hat{h}(X) - h(X)| \\ &= \mathbb{P}_{X \sim \mathcal{D}_i}(\hat{h}(X) \ne h(X)).
\end{aligned}
\end{equation}
\end{definition}

\begin{definition}[$\mathcal{H}$-divergence]
Given two induced task feature space distributions $\tilde{\mathcal{D}}_s, \tilde{\mathcal{D}}_t$ and a hypothesis space $\mathcal{H}$, the $\mathcal{H}$-divergence between $\tilde{\mathcal{D}}_s$ and $\tilde{\mathcal{D}}_t$ is defined as:
\begin{equation}
\begin{aligned}
d_{\mathcal{H}}(\tilde{\mathcal{D}}_s, \tilde{\mathcal{D}}_t) = 2 \sup_{h \in \mathcal{H}} \left| \mathbb{E}_{X \sim \tilde{\mathcal{D}}_s}[h(X) = 1] - \mathbb{E}_{X \sim \tilde{\mathcal{D}}_t}[h(X) = 1] \right|.
\end{aligned}
\end{equation}
\end{definition}

\begin{lemma}[Error Upper Bound without Cross-Task Knowledge Transfer~\cite{zhao2019learning}]
\label{ap-bound1}
Let $\tilde{\mathbb{P}}_\mathcal{S}$ and $\tilde{\mathbb{P}}_\mathcal{T}$ denote the induced distribution over the feature space for each distribution $\mathbb{P}_\mathcal{S}$ and $\mathbb{P}_\mathcal{T}$ over the original input space. The following inequality holds for the risk $\epsilon_{0}^\mathcal{T}(\hat{h})$ with single step adaptation on the target distribution $\mathbb{P}_\mathcal{T}$:
\begin{equation}
\begin{aligned}
\epsilon_{0}^\mathcal{T}(\hat{h}) \leq \min\{&\epsilon^\mathcal{S}(h^\mathcal{S}, h^\mathcal{T}), \epsilon^\mathcal{T}(h^\mathcal{S}, h^\mathcal{T})\} + \\&\epsilon^\mathcal{S}(\hat{h}) + d_{\mathcal{H}}(\tilde{\mathbb{P}}_\mathcal{S}, \tilde{\mathbb{P}}_\mathcal{T}),
\end{aligned}
\end{equation}
where $d_{\mathcal{H}}$ represents the $\mathcal{H}$-divergence.
\end{lemma}

\noindent \textbf{Remark.} 
This bound was first derived by~\cite{zhao2019learning}. The first term measures disagreement between the source and target labeling functions, the second is the source error, and the third quantifies the discrepancy between the marginal feature distributions. The bound therefore identifies three key factors for successful task adaptation: small source risk, close marginal distributions, and consistent labeling functions across tasks. 

{\noindent\textbf{Further Analysis.}
Lemma~\ref{ap-bound1} provides an upper bound suggesting that the generated classifier can achieve lower error than task-isolated classifiers when tasks share structure. This supports using a hypernetwork rather than maintaining separate heads for each task: the shared layer captures useful regularities, while the frozen layer constrains deviation.}

\begin{lemma} \label{ap:lemma-C10}
Let $\tilde{\mathbb{P}}_\mathcal{S}$ and $\tilde{\mathbb{P}}_\mathcal{T}$ denote the induced distribution over the feature space for each distribution $\mathbb{P}_\mathcal{S}$ and $\mathbb{P}_\mathcal{T}$ over the original input space. Then for any $h^\mathcal{S} \in \mathcal{H}, h^\mathcal{T} \in \mathcal{H}$, we have
\begin{equation}
    |\epsilon^\mathcal{S}(h^\mathcal{S}, h^\mathcal{T}) - \epsilon^\mathcal{T}(h^\mathcal{S}, h^\mathcal{T})| \leq d_{\mathcal{H}}(\tilde{\mathbb{P}}_\mathcal{S}, \tilde{\mathbb{P}}_\mathcal{T}).
\end{equation}
\end{lemma}

\begin{proof}
By definition, for any $h^\mathcal{S} \in \mathcal{H}, h^\mathcal{T} \in \mathcal{H}$, we have:
\begin{equation}\label{eq:4}
\begin{aligned}
&\left|\epsilon^\mathcal{S}(h^\mathcal{S}, h^\mathcal{T}) - \epsilon^\mathcal{T}(h^\mathcal{S}, h^\mathcal{T}) \right| \\
= \sup_{h \in \mathcal{H}} &\left| \mathbb{E}_{X \sim \mathbb{P}_\mathcal{S}} |h^\mathcal{S}(X) - h^\mathcal{T}(X)|  - \mathbb{E}_{X \sim \mathbb{P}_\mathcal{T}} |h^\mathcal{S}(X) - h^\mathcal{T}(X)|  \right| \\
= \sup_{h \in \mathcal{H}} &\left| \mathbb{E}_{X \sim \mathbb{P}_\mathcal{S}} [h^\mathcal{S}(X) - h^\mathcal{T}(X)] - \mathbb{E}_{X \sim \mathbb{P}_\mathcal{T}} [h^\mathcal{S}(X) - h^\mathcal{T}(X)] \right|.
\end{aligned}
\end{equation}

Since $\| \cdot \|_{\infty} \leq 1$ for all $h \in \mathcal{H}$, we have $0 \leq |h^\mathcal{S}(X) - h^\mathcal{T}(X)| \leq 1$ for all $X \in \mathbb{P}_\mathcal{S}/\mathbb{P}_\mathcal{T}$, where $h^\mathcal{S}, h^\mathcal{T} \in \mathcal{H}$.
Here we define a hypothesis space $\hat{\mathcal{H}} := \left\{ \mathrm{sgn} ( |h^\mathcal{S}(X) - h^\mathcal{T}(X)| - z ) \mid h^\mathcal{S}, h^\mathcal{T} \in \mathcal{H}, 0 \leq z \leq 1 \right\}$.
Then we use Fubini’s theorem to bound:
\begin{equation} \label{eq:5}
\begin{aligned}
&\left| \mathbb{E}_{X \sim \mathbb{P}_\mathcal{S}} [|h^\mathcal{S}(X) - h^\mathcal{T}(X)|] - \mathbb{E}_{X \sim \mathbb{P}_\mathcal{T}} [|h^\mathcal{S}(X) - h^\mathcal{T}(X)|] \right| \\
= &\left| \int_{0}^{1} ( \text{Pr}^\mathcal{S} ( |h^\mathcal{S} - h^\mathcal{T}|>z ) - \text{Pr}^\mathcal{T} ( |h^\mathcal{S} - h^\mathcal{T}|>z ) ) dz \right| \\
\leq &\int_{0}^{1} \left| \text{Pr}^\mathcal{S} ( |h^\mathcal{S} - h^\mathcal{T}|>z ) - \text{Pr}^\mathcal{T} ( |h^\mathcal{S} - h^\mathcal{T}|>z ) \right| dz \\
= &\sup_{z \in [0, 1]} \left| \text{Pr}^\mathcal{S} ( |h^\mathcal{S} - h^\mathcal{T}|>z ) - \text{Pr}^\mathcal{T} ( |h^\mathcal{S} - h^\mathcal{T}|>z ) \right|.
\end{aligned}
\end{equation}

Combining~\eqref{eq:4} and~\eqref{eq:5}, and in view of the definition of $\mathcal{H}$-divergence, we have:
\begin{equation}
\begin{aligned}
    &\sup_{h^\mathcal{S}, h^\mathcal{T} \in \mathcal{H}}\sup_{z \in [0, 1]} \left| \text{Pr}^\mathcal{S} ( |h^\mathcal{S} - h^\mathcal{T}|>z ) - \text{Pr}^\mathcal{T} ( |h^\mathcal{S} - h^\mathcal{T}|>z ) \right| \\
    &= 2 \sup_{\hat{h} \in \hat{\mathcal{H}}} \left| \text{Pr}^\mathcal{S}(\hat{h}(X) = 1) - \text{Pr}^\mathcal{T}(\hat{h}(X) = 1) \right| \\
    &= 2 \sup_{\hat{h} \in \hat{\mathcal{H}}} \left| \text{Pr}^\mathcal{S}(\hat{h}) - \text{Pr}^\mathcal{T}(\hat{h}) \right| \\
    &= d_{\hat{\mathcal{H}}}(\tilde{\mathbb{P}}_\mathcal{S}, \tilde{\mathbb{P}}_\mathcal{T}) \\
    &\leq d_{\mathcal{H}}(\tilde{\mathbb{P}}_\mathcal{S}, \tilde{\mathbb{P}}_\mathcal{T}).
\end{aligned}
\end{equation}
\end{proof}

\begin{theorem} [Error Upper Bound with Task-conditioned Transfer]
\label{ap-bound2}
Let $\tilde{\mathbb{P}}_\mathcal{S}$ and $\tilde{\mathbb{P}}_\mathcal{T}$ denote the induced distribution over the feature space for each distribution $\mathbb{P}_\mathcal{S}$ and $\mathbb{P}_\mathcal{T}$ over the original input space. The risk $\epsilon^\mathcal{T}(\hat{h})$ under task-conditioned transfer (with mixed weight $w_0 + w_1 = 1$, $w_0 \geq 0$, $w_1 \geq 0$, and $\hat{h} = w_0 \hat{h}^\mathcal{S} + w_1 \hat{h}^\mathcal{T}$) is upper bounded by:
\begin{equation} \label{apeq:cmp-our-bound}
\epsilon^\mathcal{T}(\hat{h}) \leq \epsilon^\mathcal{T}(\hat{h}, h^\mathcal{S}) + \epsilon^\mathcal{T}(h^\mathcal{S}, h^\mathcal{T}).
\end{equation}
\end{theorem}

\begin{proof}
    \begin{equation}
\begin{aligned}
\epsilon^\mathcal{T}(\hat{h}) &= \epsilon^\mathcal{T}(\hat{h}, h^\mathcal{T}) \\
&= \mathbb{E}_{x \sim \mathbb{P}_\mathcal{T}}[|\hat{h}(x) - h^\mathcal{T}(x)|] \\
&= \mathbb{E}_{x \sim \mathbb{P}_\mathcal{T}}[|\hat{h}(x) - h^\mathcal{S}(x) + h^\mathcal{S}(x) - h^\mathcal{T}(x)|] \\
&\leq \mathbb{E}_{x \sim \mathbb{P}_\mathcal{T}}[|\hat{h}(x) - h^\mathcal{S}(x)|] + \mathbb{E}_{x \sim \mathbb{P}_\mathcal{T}}[|h^\mathcal{S}(x) - h^\mathcal{T}(x)|] \\
&= \epsilon^\mathcal{T}(\hat{h}, h^\mathcal{S}) + \epsilon^\mathcal{T}(h^\mathcal{S}, h^\mathcal{T})
\end{aligned}
\end{equation}

\noindent \textbf{Comparison of Error Upper Bounds.} 
From Lemma~\ref{ap:lemma-C10}, our bound in \eqref{apeq:cmp-our-bound} is further bounded by:

\begin{equation} 
\begin{aligned}
\epsilon^\mathcal{T}(\hat{h}) &\leq \epsilon^\mathcal{T}(\hat{h}, h^\mathcal{S}) + \epsilon^\mathcal{T}(h^\mathcal{S}, h^\mathcal{T}) \\
&\leq \epsilon^\mathcal{S}(\hat{h}, h^\mathcal{S}) + d_{\mathcal{H}}(\tilde{\mathbb{P}}_\mathcal{S}, \tilde{\mathbb{P}}_\mathcal{T}) + \epsilon^\mathcal{T}(h^\mathcal{S}, h^\mathcal{T}) \\
&= \epsilon^\mathcal{S}(\hat{h}) + \epsilon^\mathcal{T}(h^\mathcal{S}, h^\mathcal{T}) + d_{\mathcal{H}}(\tilde{\mathbb{P}}_\mathcal{S}, \tilde{\mathbb{P}}_\mathcal{T})
\end{aligned}
\end{equation} 

We further introduce a density ratio $\frac{\text{Pr}^\mathcal{T}(x)}{\text{Pr}^\mathcal{S}(x)}$ to represent the divergence between the source and target tasks:

\begin{equation} 
\begin{aligned}
\epsilon^\mathcal{T}(\hat{h}) &= \int |\hat{h}(x) - h^\mathcal{S}(x)| \cdot \text{Pr}^\mathcal{T}(x) dx + \epsilon^\mathcal{T}(h^\mathcal{S}, h^\mathcal{T}) \\
&= \int |\hat{h}(x) - h^\mathcal{S}(x)| \cdot \frac{\text{Pr}^\mathcal{T}(x)}{\text{Pr}^\mathcal{S}(x)} \cdot \text{Pr}^\mathcal{S}(x) dx + \epsilon^\mathcal{T}(h^\mathcal{S}, h^\mathcal{T}) \\
&= \mathbb{E}_{x \sim \mathbb{P}_\mathcal{S}} \frac{\text{Pr}^\mathcal{T}(x)}{\text{Pr}^\mathcal{S}(x)} \cdot |\hat{h}(x) - h^\mathcal{S}(x)|  + \epsilon^\mathcal{T}(h^\mathcal{S}, h^\mathcal{T}) \\
&=\frac{\text{Pr}^\mathcal{T}(x)}{\text{Pr}^\mathcal{S}(x)}\epsilon^\mathcal{S}(\hat{h}) + \epsilon^\mathcal{T}(h^\mathcal{S}, h^\mathcal{T})\\
&=\epsilon^\mathcal{S}(\hat{h}) + \epsilon^\mathcal{T}(h^\mathcal{S}, h^\mathcal{T}),
\end{aligned}
\end{equation} 

Since the density ratio $\frac{\text{Pr}^\mathcal{T}(x)}{\text{Pr}^\mathcal{S}(x)}$ is generally unobservable, it is commonly treated as a constant and omitted. We next consider two cases.
If $\epsilon^\mathcal{S}(h^\mathcal{S}, h^\mathcal{T}) \leq \epsilon^\mathcal{T}(h^\mathcal{S}, h^\mathcal{T})$, then we have:
\begin{equation}
\begin{aligned}
\epsilon_{0}^\mathcal{T}(\hat{h}) \leq \epsilon^\mathcal{S}(h^\mathcal{S}, h^\mathcal{T}) + \epsilon^\mathcal{S}(\hat{h}) + d_{\mathcal{H}}(\tilde{\mathbb{P}}_\mathcal{S}, \tilde{\mathbb{P}}_\mathcal{T}),
\end{aligned}
\end{equation}

Given that
\begin{equation}
\begin{aligned}
\epsilon^\mathcal{T}(\hat{h}) &\leq \epsilon^\mathcal{S}(\hat{h}) + \epsilon^\mathcal{T}(h^\mathcal{S}, h^\mathcal{T}) \\
&\leq \epsilon^\mathcal{S}(h^\mathcal{S}, h^\mathcal{T}) + \epsilon^\mathcal{S}(\hat{h}) + d_{\mathcal{H}}(\tilde{\mathbb{P}}_\mathcal{S}, \tilde{\mathbb{P}}_\mathcal{T}),
\end{aligned}
\end{equation}
it follows that the error upper bound of $\epsilon^\mathcal{T}(\hat{h})$ is tighter than that of $\epsilon_{0}^\mathcal{T}(\hat{h})$.

Similarly, if $\epsilon^\mathcal{S}(h^\mathcal{S}, h^\mathcal{T}) \geq \epsilon^\mathcal{T}(h^\mathcal{S}, h^\mathcal{T})$, then:
\begin{equation}
\begin{aligned}
\epsilon_{0}^\mathcal{T}(\hat{h}) &\leq \epsilon^\mathcal{T}(h^\mathcal{S}, h^\mathcal{T}) + \epsilon^\mathcal{S}(\hat{h}) + d_{\mathcal{H}}(\tilde{\mathbb{P}}_\mathcal{S}, \tilde{\mathbb{P}}_\mathcal{T}) \\
&\leq \epsilon^\mathcal{S}(h^\mathcal{S}, h^\mathcal{T}) + \epsilon^\mathcal{S}(\hat{h}) + d_{\mathcal{H}}(\tilde{\mathbb{P}}_\mathcal{S}, \tilde{\mathbb{P}}_\mathcal{T}),
\end{aligned}
\end{equation}
which again implies that the error upper bound of $\epsilon^\mathcal{T}(\hat{h})$ is tighter than that of $\epsilon_{0}^\mathcal{T}(\hat{h})$.

\end{proof}

\begin{theorem}[Error Upper Bound with Continual Cross-Task Knowledge Transfer]
\label{ap-bound3}
Let $\tilde{\mathbb{P}}_{G_{t-1}}$ and $\tilde{\mathbb{P}}_{G^t}$ denote the induced feature distributions of two consecutive target graphs at steps $t{-}1$ and $t$. The risk $\epsilon_{t}(\hat{h})$ under continual cross-task knowledge transfer (with mixed weight $w_{t-1} + w_t = 1$, $w_{t-1}, w_t \geq 0$, and $\hat{h} = w_{t-1} \hat{h}_{t-1} + w_t \hat{h}_t$) is upper bounded by:
\begin{equation}
\epsilon_t(\hat{h}) \leq \epsilon_t(\hat{h}, h_{t-1}) + \epsilon_t(h_{t-1}, h_t).
\end{equation}
\end{theorem}

\begin{proof}
Similarly, from Theorem~\ref{ap-bound2}, we have:
\begin{equation}
\epsilon^\mathcal{T}(\hat{h}) \leq \epsilon^\mathcal{T}(\hat{h}, h^\mathcal{S}) + \epsilon^\mathcal{T}(h^\mathcal{S}, h^\mathcal{T}).
\end{equation}
By substituting $\mathcal{T}$ with $t$ and $\mathcal{S}$ with $t-1$, we obtain the following inequality, which holds throughout the continual task adaptation process:
\begin{equation}
\epsilon^t(\hat{h}) \leq \epsilon^t(\hat{h}, h^{t-1}) + \epsilon^t(h^{t-1}, h^t).
\end{equation}
That is,
\begin{equation}
\epsilon_t(\hat{h}) \leq \epsilon_t(\hat{h}, h_{t-1}) + \epsilon_t(h_{t-1}, h_t).
\end{equation}

\noindent \textbf{Comparison of Error Upper Bounds.}  
In particular, Theorem~\ref{ap-bound3} can be viewed as a special case of Theorem~\ref{ap-bound2}, where the $t$-th task serves as the target task for adaptation from task $t{-}1$. Therefore, the same ordering of error upper bounds holds, and the bound remains tighter than that of $\epsilon_{0}^{\mathcal{T}}(\hat{h})$.
\end{proof}

\noindent \textbf{Remark (Effect of Hypernetwork-Based Parameter Sharing on Error Transfer):}
The bound in Theorem~\ref{ap-bound3} highlights that the risk at step $t$ can be decomposed into two components: the discrepancy between the adapted hypothesis $\hat{h}$ and the previous-task hypothesis $h_{t-1}$, and the discrepancy between hypotheses of two consecutive tasks.
While the inequality itself follows from standard arguments, the design of \ourmethod induces favorable conditions that help control both terms.

In particular, the hypernetwork generates task-specific classifier heads through a shared parameterization, where a subset of parameters is frozen and shared across tasks while only a small task-dependent component is updated. This structured parameter sharing constrains the hypothesis space so that successive classifiers $\{h_{t-1}, h_t\}$ are not learned independently, but remain coupled through shared representations. As a result, the discrepancy term $\epsilon_t(h_{t-1}, h_t)$ is implicitly regularized, reflecting smoother transitions between consecutive tasks.

Moreover, by conditioning the hypernetwork on evolving task signatures, the adapted hypothesis $\hat{h}$ is biased toward solutions that interpolate between previously learned classifiers and the current task-specific head. This reduces the mismatch between $\hat{h}$ and $h_{t-1}$, thereby controlling the term $\epsilon_t(\hat{h}, h_{t-1})$ during continual adaptation.

Taken together, although Theorem~\ref{ap-bound3} does not introduce a new form of generalization bound, it offers a theoretical perspective on why hypernetwork-based classifier generation with partial parameter freezing can lead to tighter effective error control in continual settings. Under the proposed design, the bound becomes practically meaningful because cross-task knowledge is preserved and transferred through shared parameters, while task-specific adaptability is maintained through lightweight task-conditioned updates.

\begin{table*}[!t]

\centering
\resizebox{0.6\textwidth}{!}{
\begin{tabular}{c|cccc}
\toprule
\textbf{Datasets} & \textbf{CoraFull} & \textbf{Arxiv} & \textbf{Reddit} & \textbf{Products} \\ 
\midrule
\#Nodes & 19,793 &169,343 &227,853 &2,449,028  \\ 
\#Edges & 130,622 & 1,166,243 & 114,615,892 & 61,859,036 \\
\#Classes & 70 & 40 & 40 & 46 \\
\#Tasks & 35 & 20 & 20 & 23 \\
\midrule
Avg. nodes per task &660 &8,467 &11,393 &122,451  \\
Avg. edges per task &4,354 &58,312 &5,730,794 &2,689,523\\
\bottomrule
\end{tabular}
}
\caption{Key statistics of the graph datasets.}
\label{datasta}
\end{table*}

\section{Experiment} \label{ap:exp}

\subsection{Dataset Description} \label{app:data}

Following CGLB~\cite{zhang2022cglb}, we use four large GCIL datasets. Their statistics are summarized in Table~\ref{datasta}.

\begin{itemize} [leftmargin=1.5em]
\item \textbf{CoraFull}\footnote{\url{https://docs.dgl.ai/en/1.1.x/generated/dgl.data.CoraFullDataset.html}}: A citation network with 70 classes, where nodes represent papers and edges represent citation links.
\item \textbf{Arxiv}\footnote{\url{https://ogb.stanford.edu/docs/nodeprop/\#ogbn-arxiv}}: A citation network of Computer Science papers indexed by MAG~\cite{sinha2015overview}. Each node denotes a paper and each edge denotes a citation. Nodes are classified into 40 subject areas, and node features are computed as the average word embedding of words in the title and abstract.
\item \textbf{Reddit}\footnote{\url{https://docs.dgl.ai/en/1.1.x/generated/dgl.data.RedditDataset.html\#dgl.data.RedditDataset}}: A graph of Reddit posts generated in September 2014, where each post belongs to a community or subreddit. Nodes represent posts, and edges connect posts when a user has commented on both. Node features are derived from attributes including title, content, post score, and comment count.
\item \textbf{Products}\footnote{\url{https://ogb.stanford.edu/docs/nodeprop/\#ogbn-products}}: An Amazon product co-purchasing network, where nodes represent products and edges indicate that two products are purchased together. Node features are constructed from dimensionality-reduced bag-of-words representations of product descriptions.
\end{itemize}

\subsection{Baseline Details} \label{app:baseline}
\begin{itemize} [leftmargin=1.5em]
\item \textbf{EWC}~\cite{kirkpatrick2017overcoming} is a regularization-based method that adds a quadratic penalty on the model parameters according to their importance to the previous tasks to maintain the performance on previous tasks.
\item \textbf{MAS}~\cite{aljundi2018memory} preserves the parameters important to previous tasks based on the sensitivity of the predictions to the changes in the parameters.
\item \textbf{GEM}~\cite{lopez2017gradient} stores representative data in the episodic memory and proposes to modify the gradients of the current task with the gradient calculated
on the memory data to tackle the forgetting problem.
\item \textbf{LwF}~\cite{li2017learning} employs knowledge distillation to minimize the discrepancy between the logits of the old and the new models to preserve the knowledge of the previous tasks.
\item \textbf{TWP}~\cite{liu2021overcoming} proposes to preserve the important parameters in the topological aggregation and loss minimization for previous tasks via regularization terms.
\item \textbf{ERGNN}~\cite{zhou2021overcoming} is a replay-based method that constructs memory data by storing representative nodes selected from previous tasks.
\item \textbf{SSM}~\cite{zhang2022sparsified} incorporates the explicit topological information of selected nodes in the form of sparsified computation subgraphs into the memory for graph continual learning.
\item \textbf{SEM}~\cite{zhang2023ricci} improves SSM by storing the most informative topological information via the Ricci curvature-based graph sparsification technique.
\item \textbf{CaT}~\cite{liu2023cat} condenses each graph to a small synthesized replayed graph and stores it in a condensed graph memory with historical replay graphs. Moreover, graph continual learning is accomplished by updating the model directly with the condensed graph memory.
\item \textbf{DeLoMe}~\cite{niu2024graph} learns lossless prototypical node representations as the memory to capture the holistic graph information of previous tasks. A debiased GCL loss function is further devised to address the data imbalance between the classes in the memory data and the current data.
\item \textbf{TPP}~\cite{niu2024replay} transductively captures task-specific prototypes utilizing a Laplacian smoothing-based matching approach, achieving 100\% task ID prediction accuracy and 0\% forgetting ratio.
\end{itemize}

\subsection{Evaluation and Implementation}
We report the performance matrix $M \in \mathbb{R}^{T \times T}$, a lower triangular matrix where $M_{i,j}$ (for $i \geq j$) denotes the performance on task $j$ after evaluating on task $i$.
To evaluate the performance of continual learning, we adopt two commonly used metrics, Average Accuracy (AA) as $\text{AA}=\frac{1}{T}\sum_{i=1}^T M_{T,i}$ and Average Forgetting (AF) as $\text{AF}=\frac{1}{T-1}\sum_{i=1}^{T-1} (M_{T,i} - M_{i,i})$.
The proposed method is implemented under the CGLB library~\cite{zhang2022cglb}.
Following the same setting in TPP~\cite{niu2024replay}, \ourmethod adopts a two-layer SGC~\cite{wu2019simplifying} as backbone with the same parameters in SEM~\cite{zhang2023ricci}.
The pre-trained GNN encoder and the hypernetwork are both randomly initialized on the first task, and the GNN encoder is frozen after a single round of unsupervised pretraining without further parameter updates.
All reported results are averaged over 5 runs with standard deviations.

\subsection{Configurations}
We conduct experiments with the following setup:
\begin{itemize} [leftmargin=1.5em]
    \item Operating System: Ubuntu 20.04 LTS.
    \item CPU: Intel(R) Xeon(R) Gold 6240 CPU @ 2.60GHz, 256GB RAM.
    \item GPU: Tesla V100 PCIe 32GB GPU.
    \item Software: Python 3.7, Pytorch 1.8, CUDA 11.0, and Pytorch-Geometric 2.0.1.
\end{itemize}


\subsection{Comparisons on Trainable Parameters and Runtime}

{Based on Appendix~\ref{ap:para-effi}, the number of trainable parameters for TPP is $P_{\text{tpp}} = T(d+1)C$, while \ourmethod requires $P_{\text{hyper}} = (d+1)h + Td$, where $d$ is the feature dimension, $C$ is the number of classes per task, $T$ is the number of tasks, and $h$ is the hidden dimension of the hypernetwork (with $h \ll d$). Using the benchmark configurations and setting $C=2$ for each task, we compute the \textbf{total trainable parameter counts} for \ourmethod and the TPP classifier on all datasets, as summarized in Table~\ref{paramcompare}. These results show that \ourmethod is more parameter-efficient than assigning a separate classifier head to each task.
}

\begin{table*}[ht]

\centering
\resizebox{\textwidth}{!}{
\begin{tabular}{c|cccc}
\toprule
\textbf{Method} & \textbf{CoraFull ($T=35$)} & \textbf{Arxiv ($T=20$)} & \textbf{Reddit ($T=20$)} & \textbf{Products ($T=23$)} \\ 
\midrule
TPP & $2 \times 35(d+1)=70d+70$ & $2 \times 20 (d + 1) = 40d + 40$ & $2 \times 20 (d + 1) = 40d + 40$ & $2 \times 23 (d + 1) = 46d + 46$ \\
Graph2Hyper & $(d + 1)h + 35d = (h + 35)d + h$ & $(d + 1)h + 20d = (h + 20)d + h$ & $(d + 1)h + 20d = (h + 20)d + h$ & $(d + 1)h + 23d = (h + 23)d + h$ \\
\bottomrule
\end{tabular}
}
\caption{{Trainable parameter comparison between Graph2Hyper and TPP across datasets.}}
\label{paramcompare}
\end{table*}

\begin{table}[t]

\centering
\resizebox{0.5\textwidth}{!}{
\begin{tabular}{lcccc}
\toprule
\textbf{Method} & \textbf{CoraFull} & \textbf{Arxiv} & \textbf{Reddit} & \textbf{Products} \\
\midrule
\multicolumn{5}{l}{\textbf{TPP}} \\
\midrule
Training Time (s) & 294.42 & 148.34 & 347.83 & 1475.75 \\
Inference Time (s) & 51.36 & 12.28 & 58.07 & 134.54 \\
Max GPU Mem. (MiB) & 1636.65 & 270.10 & 8344.95 & 11780.42 \\
\midrule
\midrule
\multicolumn{5}{l}{\textbf{\ourmethod}} \\
\midrule
Training Time (s) & 44.76 & 22.96 & 124.36 & 430.63 \\
Inference Time (s) & 11.62 & 2.20 & 38.53 & 110.71 \\
Max GPU Mem. (MiB) & 383.87 & 214.72 & 8323.13 & 11766.61 \\
\bottomrule
\end{tabular}
}
\caption{{Comparison on runtime and peak GPU memory usage of Graph2Hyper and TPP.}}
\label{runtime_memory}
\end{table}

{Table~\ref{runtime_memory} reports training time, inference time, and memory usage for \ourmethod and TPP across all datasets. \ourmethod uses substantially fewer trainable parameters than TPP, and its training time is comparable or shorter because of the shared hypernetwork. The parameter-efficient design also reduces computational overhead during training.}

\subsection{Additional Results on Broader Class Counts Per Task}
\label{apsec:ad-task}

The default GCIL protocol fixes the number of classes per task to two, which yields a very small task-specific classifier head. Although this setting is widely adopted for fair comparison, it provides limited insight into how a method scales when each task becomes more complex. To further evaluate the scalability of \ourmethod under broader task formulations, we conduct additional experiments with larger numbers of classes per task.

Specifically, we construct task sequences in which each task contains 3 or 5 classes while keeping all other settings unchanged. The results are reported in Table~\ref{gcil_three_class} and Table~\ref{gcil_five_class}. Across all four datasets, \ourmethod maintains stable performance as the number of classes per task increases, indicating that the hypernetwork can effectively generate classifier heads with higher output dimensionality without degrading accuracy.

These results complement the main paper by showing that \ourmethod is not restricted to the two-classes-per-task setting and generalizes well to tasks with broader label spaces. Extending the task formulation to uneven class counts or highly imbalanced label distributions introduces additional challenges for future investigation.

\begin{table*}[!t]

\centering
\resizebox{.9\linewidth}{!}{
\begin{tabular}{c|cc|cc|cc|cc}
\toprule
\multirow{2}{*}{\textbf{Method}} & \multicolumn{2}{c|}{\textbf{CoraFull}} & \multicolumn{2}{c|}{\textbf{Arxiv}} & \multicolumn{2}{c|}{\textbf{Reddit}} & \multicolumn{2}{c}{\textbf{Products}} \\
\cmidrule(lr){2-3} \cmidrule(lr){4-5} \cmidrule(lr){6-7} \cmidrule(lr){8-9}
& AA/\% $\uparrow$ & AF/\% $\uparrow$ & AA/\% $\uparrow$ & AF/\% $\uparrow$ & AA/\% $\uparrow$ & AF/\% $\uparrow$ & AA/\% $\uparrow$ & AF/\% $\uparrow$ \\
\midrule
DMSG        & 76.08±0.08 & 2.06±0.54 & 48.33±0.54 & 2.24±0.77 & 84.53±4.59 & -14.81±4.69 & 66.00±0.40 & -0.9±1.6 \\
TPP         & 94.82±0.64 & 0.0±0.0   & 83.23±0.62 & 0.0±0.0   & 97.90±0.74 & 0.0±0.0     & 88.30±0.55 & 0.0±0.0  \\
\textbf{Graph2Hyper} & 97.10±0.31 & 0.0±0.0   & 84.17±0.38 & 0.0±0.0   & 98.57±0.63 & 0.0±0.0     & 89.27±0.31 & 0.0±0.0  \\
\bottomrule
\end{tabular}
}
\caption{{Performance (\% ± standard deviation) under the GCIL setting (3 classes per task).}}
\label{gcil_three_class}
\end{table*}

\begin{table*}[!t]
\centering
\resizebox{.9\linewidth}{!}{
\begin{tabular}{c|cc|cc|cc|cc}
\toprule
\multirow{2}{*}{\textbf{Method}} & \multicolumn{2}{c|}{\textbf{CoraFull}} & \multicolumn{2}{c|}{\textbf{Arxiv}} & \multicolumn{2}{c|}{\textbf{Reddit}} & \multicolumn{2}{c}{\textbf{Products}} \\
\cmidrule(lr){2-3} \cmidrule(lr){4-5} \cmidrule(lr){6-7} \cmidrule(lr){8-9}
& AA/\% $\uparrow$ & AF/\% $\uparrow$ & AA/\% $\uparrow$ & AF/\% $\uparrow$ & AA/\% $\uparrow$ & AF/\% $\uparrow$ & AA/\% $\uparrow$ & AF/\% $\uparrow$ \\
\midrule
DMSG        & 76.95±0.17 & 3.58±0.41 & 45.55±0.54 & 4.95±0.59 & 82.51±8.59 & -15.05±9.52 & 64.23±1.10 & -4.20±0.50 \\
TPP         & 95.21±0.82 & 0.0±0.0   & 74.97±0.41 & 0.0±0.0   & 91.79±0.80 & 0.0±0.0     & 83.39±0.47 & 0.0±0.0    \\
\textbf{Graph2Hyper} & 96.17±0.64 & 0.0±0.0   & 76.25±0.11 & 0.0±0.0   & 96.46±0.29 & 0.0±0.0     & 87.22±0.43 & 0.0±0.0    \\
\bottomrule
\end{tabular}
}
\caption{{Performance (\% ± standard deviation) under the GCIL setting (5 classes per task).}}
\label{gcil_five_class}
\end{table*}

\begin{table*}[!t]
\centering
\resizebox{.95\linewidth}{!}{
\begin{tabular}{c|cc|cc|cc|cc}
\toprule
\multirow{2}{*}{\textbf{Task Orders}} & \multicolumn{2}{c|}{\textbf{CoraFull}} & \multicolumn{2}{c|}{\textbf{Arxiv}} & \multicolumn{2}{c|}{\textbf{Reddit}} & \multicolumn{2}{c}{\textbf{Products}} \\ 
\cmidrule(lr){2-3} \cmidrule(lr){4-5} \cmidrule(lr){6-7} \cmidrule(lr){8-9}
& AA/\% & task-ID Acc/\% & AA/\% & task-ID Acc/\% & AA/\% & task-ID Acc/\% & AA/\% & task-ID Acc/\% \\
\midrule
Ascending   & 94.83 & 100.00 & 87.18 & 100.00 & 99.48 & 100.00 & 94.71 & 100.00 \\
Descending  & 94.73 & 100.00 & 86.33 & 100.00 & 99.43 & 100.00 & 94.32 & 100.00 \\
Random      & 95.24 & 100.00 & 87.01 & 100.00 & 99.57 & 100.00 & 89.14 & 100.00 \\
\bottomrule
\end{tabular}
}
\caption{{Graph2Hyper performance and task-ID prediction accuracy under different task orders.}}
\label{taskorder}
\end{table*}

\subsection{Results of Task-ID Accuracy}

To better understand the relationship between task-ID prediction and overall continual learning performance, we report task-ID prediction accuracy alongside average accuracy (AA) and average forgetting (AF) under different task orders in Table~\ref{taskorder}. This analysis complements the main-paper results by examining whether variations in task order affect the reliability of task identification.

The results show that task-ID prediction accuracy remains consistently high across ascending, descending, and random class orders. This indicates that the task-signature bank learned by \ourmethod captures task-specific characteristics that are largely invariant to task order. Consequently, the observed zero or near-zero forgetting behavior is not an artifact of a particular task ordering, but is supported by stable task identification throughout continual learning.

These findings highlight task-ID prediction as a critical component in rehearsal-free GCIL. When task boundaries can be reliably inferred, the hypernetwork can generate the appropriate task-specific classifier head, thereby avoiding interference across tasks and preserving performance on previously learned classes.

\begin{table*}[!t]

\centering
\resizebox{.95\linewidth}{!}{
\begin{tabular}{c|ccc|ccc|ccc|ccc}
\toprule
\multirow{2}{*}{\textbf{Degree}} 
& \multicolumn{3}{c|}{\textbf{CoraFull}} 
& \multicolumn{3}{c|}{\textbf{Arxiv}} 
& \multicolumn{3}{c|}{\textbf{Reddit}} 
& \multicolumn{3}{c}{\textbf{Products}} \\

\cmidrule(lr){2-4} \cmidrule(lr){5-7} \cmidrule(lr){8-10} \cmidrule(lr){11-13}
& AA/\% & AF/\% & task-ID Acc/\% 
& AA/\% & AF/\% & task-ID Acc/\% 
& AA/\% & AF/\% & task-ID Acc/\% 
& AA/\% & AF/\% & task-ID Acc/\% \\

\midrule
0.01 & 94.20 & 0.00 & 100.00 & 85.89 & 0.00 & 100.00 & 97.46 & 0.00 & 100.00 & 93.97 & 0.00 & 100.00 \\
0.03 & 94.06 & 0.00 & 100.00 & 84.86 & 0.00 & 100.00 & 96.78 & 0.00 & 100.00 & 93.51 & 0.00 & 100.00 \\
0.05 & 93.64 & 0.00 & 100.00 & 84.27 & 0.00 & 100.00 & 95.89 & 0.00 & 100.00 & 92.47 & 0.00 & 100.00 \\
0.1  & 93.39 & 0.00 & 100.00 & 83.86 & 0.00 & 100.00 & 95.31 & 0.00 & 100.00 & 92.28 & 0.00 & 100.00 \\
0.3  & 93.15 & 0.00 & 100.00 & 83.35 & 0.00 & 100.00 & 94.13 & 0.00 & 100.00 & 92.14 & 0.00 & 100.00 \\

\bottomrule
\end{tabular}
}
\caption{{Graph2Hyper performance and task-ID prediction accuracy under different noise levels.}}
\label{noise}
\end{table*}

\subsection{Results with Different GNN Backbones}

We extend our experiments by incorporating GCN, GIN, and GAT as GNN backbones and evaluate \ourmethod on all four datasets. The results are summarized in Table~\ref{backbone}.

\noindent \textbf{Analysis.}  
Across all backbone architectures, \ourmethod exhibits consistent performance trends, indicating that the framework is not sensitive to the specific choice of GNN encoder. This behavior is expected, as the encoder is pretrained once and kept frozen throughout the incremental learning process.

As a result, the performance differences in Table~\ref{backbone} primarily reflect the representational capacity and inductive biases of different GNN architectures on the corresponding datasets, rather than differences in the continual-learning mechanism. In this setting, the key components responsible for handling graph class-incremental learning are the task-signature mechanism, the hypernetwork, and the generated classifier heads.

These results suggest that \ourmethod can be flexibly combined with various pretrained GNN encoders, while its continual adaptation capability is governed mainly by classifier-head generation and task-conditioning modules rather than by the backbone architecture itself.

\begin{table*}[ht]
\centering
\resizebox{.9\linewidth}{!}{
\begin{tabular}{c|cc|cc|cc|cc}
\toprule
\multirow{2}{*}{\textbf{Backbone}} 
& \multicolumn{2}{c|}{\textbf{CoraFull}} 
& \multicolumn{2}{c|}{\textbf{Arxiv}} 
& \multicolumn{2}{c|}{\textbf{Reddit}} 
& \multicolumn{2}{c}{\textbf{Products}} \\
\cmidrule(lr){2-3} \cmidrule(lr){4-5} \cmidrule(lr){6-7} \cmidrule(lr){8-9}
& AA/\% & AF/\% & AA/\% & AF/\% & AA/\% & AF/\% & AA/\% & AF/\% \\
\midrule
GCN & 94.36±0.46 & 0.00±0.00 & 87.68±0.39 & 0.00±0.00 & 98.88±0.10 & 0.00±0.00 & 94.69±0.90 & 0.00±0.00 \\
GIN & 94.49±0.40 & 0.00±0.00 & 86.26±0.08 & 0.00±0.00 & 99.41±0.04 & 0.00±0.00 & 93.58±1.44 & 0.00±0.00 \\
GAT & 93.92±0.45 & 0.00±0.00 & 87.52±0.12 & 0.00±0.00 & 98.64±0.13 & 0.00±0.00 & 94.44±0.55 & 0.00±0.00 \\
SGC & 94.83±0.55 & 0.00±0.00 & 87.18±0.69 & 0.00±0.00 & 99.47±0.05 & 0.00±0.00 & 94.71±1.65 & 0.00±0.00 \\
\bottomrule
\end{tabular}
}
\caption{{Performance of Graph2Hyper with different GNN backbones.}}
\label{backbone}
\end{table*}

\subsection{Robustness of Task-ID Prediction under Random Noise}
\label{apsec-robu-noise}

We further evaluate the robustness of \ourmethod under noisy graph structures by perturbing each task's graph samples with random structural noise. Specifically, we randomly add or remove edges from the input graphs with varying noise ratios while adhering to the GCIL protocol. The corresponding results, including both classification performance and task-ID prediction accuracy, are reported in Table~\ref{noise}.

As the noise level increases, we observe a moderate degradation in classification performance across all four datasets, which is expected given the increasing distortion of graph structure.
Importantly, task-ID prediction accuracy remains largely stable even under substantial structural perturbations.
This suggests that the task-signature representations used for task identification capture global and task-level characteristics robust to local edge-level noise.

Stable task-ID prediction under noisy conditions plays a key role in supporting forget-free behavior in \ourmethod. Because the hypernetwork generates a dedicated classifier head conditioned on the inferred task identity, reliable task identification ensures that updates and predictions are correctly aligned with the corresponding task, thereby mitigatfing cross-task interference even when input graphs are corrupted.



\subsection{Beyond Class-IL: Robustness to Domain-Incremental Drift}
\label{apsec:domain-il}

Beyond the standard Class-IL evaluation in the main paper, we further examine whether \ourmethod remains effective when the drift of the task stream originates from heterogeneous graph domains rather than from new classes within a single graph. This setting is widely referred to as Domain-IL in the continual learning literature, and it more closely reflects practical scenarios in which a deployed model is required to integrate graphs from different sources, such as academic citation networks, e-commerce co-purchase graphs, web hyperlink graphs, and online social networks.

\noindent\textbf{Datasets.}
We employ a collection of fifteen public graph datasets that span five graph domains, namely Academic, Co-purchase, Web, Social, and Airline. The detailed statistics, including the number of nodes, edges, features, classes, and the homophily ratio of each graph, are summarized in Table~\ref{datasets}. Datasets within the same domain share similar generative processes and feature semantics, while datasets across different domains differ substantially in both topology and feature distribution. This collection allows us to construct task streams in which the drift between consecutive tasks is genuinely cross-domain rather than merely intra-graph.

\begin{table*}[ht]
  \centering

  \resizebox{0.65\linewidth}{!}{
    \begin{tabular}{llrrrrr}
    \toprule
    \textbf{Dataset} & \textbf{Domain} & \textbf{\# Nodes} & \textbf{\# Edges} &
    \textbf{\# Features} & \textbf{\# Classes} & \textbf{Homophily} \\
    \midrule

    Cora        & Academic    & 2,708  & 5,429   & 1,433 & 7  & 0.81 \\
    Citeseer    & Academic    & 3,327  & 4,732   & 3,703 & 6  & 0.74 \\
    PubMed      & Academic    & 19,717 & 44,338  & 500   & 3  & 0.80 \\
    CoauthorCS  & Academic    & 18,333 & 163,788 & 6,805 & 15 & 0.81 \\
    DBLP        & Academic    & 17,716 & 105,734 & 1,639 & 4  & 0.83 \\
    \midrule

    Photo       & Co-purchase & 7,650  & 119,081 & 745   & 8  & 0.83 \\
    Computer    & Co-purchase & 13,752 & 245,778 & 767   & 10 & 0.78 \\
    \midrule

    WikiCS      & Web         & 11,701 & 431,726 & 300   & 10 & 0.65 \\
    Facebook    & Web         & 22,470 & 342,004 & 128   & 4  & 0.89 \\
    Chameleon   & Web         & 2,277  & 36,101  & 2,325 & 5  & 0.24 \\
    Squirrel    & Web         & 5,201  & 217,073 & 2,089 & 5  & 0.22 \\
    \midrule

    GitHub       & Social     & 37,700 & 578,006 & 128   & 2  & 0.85 \\
    LastFMAsia   & Social     & 7,624  & 55,612  & 128   & 18 & 0.87 \\
    DeezerEurope & Social     & 28,281 & 185,504 & 128   & 2  & 0.53 \\
    \midrule

    Airport      & Airline    & 3,188  & 18,631  & 4     & 4  & 0.72 \\

    \bottomrule
    \end{tabular}
  }
  \caption{Statistics of datasets used in the Domain-IL evaluation.}
  \label{datasets}
\end{table*}

\noindent\textbf{Construction of Task Streams.}
We construct six incremental groups whose composition is summarized in Table~\ref{groups}. Each group contains three or four graphs drawn from different domains, designed so that successive tasks within a group exhibit clear cross-domain shifts in both topology and node features. Throughout the experiments, the order in which graphs appear within each group follows the listing in Table~\ref{groups}.

\begin{table}[t]
  \centering

  \resizebox{\linewidth}{!}{
    \begin{tabular}{lcrrrr}
    \toprule
    \textbf{Group} & \multicolumn{1}{c}{\textbf{Graph Series from Different Domains}} \\
    \midrule
    Group 1  &  GitHub, LastFMAsia, DeezerEurope \\
    Group 2  &  WikiCS, Facebook, Chameleon, Squirrel \\
    Group 3  &  Citeseer, Pubmed, CoauthorCS, DBLP \\
    Group 4  &  Pubmed, Photo, WikiCS, Airport \\
    Group 5  &  CoauthorCS, Computer, Chameleon, DeezerEurope \\
    Group 6  &  Cora, Facebook, LastFMAsia, Squirrel \\
    \bottomrule
    \end{tabular}}
      \caption{Statistics of incremental groups used in the Domain-IL evaluation. Each group defines a sequence of graphs drawn from different domains.}
  \label{groups}
\end{table}

\noindent\textbf{Baselines and Evaluation Protocol.}
We compare \ourmethod against representative continual learning baselines, including general continual learning methods (Fine-Tune, Joint, EWC~\cite{kirkpatrick2017overcoming}, MAS~\cite{aljundi2018memory}, GEM~\cite{lopez2017gradient}, LwF~\cite{li2017learning}) and graph-specific continual learning methods (TWP~\cite{liu2021overcoming}, ER-GNN~\cite{zhou2021overcoming}, SSM~\cite{zhang2022sparsified}, DeLoMe~\cite{niu2024graph}, TPP~\cite{niu2024replay}, PDGNNs~\cite{zhang2024topology}, and the most recent Domain-IL method GraphKeeper~\cite{guographkeeper}). The Average Accuracy (AA) and Average Forgetting (AF) metrics follow the same definition as in the main paper.

\begin{table*}[ht]
\renewcommand{\arraystretch}{1.0}
  \centering

    \resizebox{\linewidth}{!}{
    \begin{tabular}{ccccccccccccc}
    \toprule
    \multirow{2}[2]{*}{\textbf{Method}}      & \multicolumn{2}{c}{\textbf{Group 1}} & \multicolumn{2}{c}{\textbf{Group 2}} & \multicolumn{2}{c}{\textbf{Group 3}} & \multicolumn{2}{c}{\textbf{Group 4}} & \multicolumn{2}{c}{\textbf{Group 5}} & \multicolumn{2}{c}{\textbf{Group 6}}\\
    \cmidrule(r){2-3} \cmidrule(r){4-5} \cmidrule(r){6-7} \cmidrule(r){8-9} \cmidrule(r){10-11} \cmidrule{12-13}
     & AA $\uparrow$  & AF $\uparrow$    & AA $\uparrow$  & AF $\uparrow$    & AA $\uparrow$  & AF $\uparrow$    & AA $\uparrow$  & AF $\uparrow$   & AA $\uparrow$  & AF $\uparrow$ & AA $\uparrow$  & AF $\uparrow$\\
    \midrule

    Fine-Tune   & 23.9\scalebox{\myscale}{±0.1} & -72.7\scalebox{\myscale}{±0.3\textcolor{white}{0}} & 17.1\scalebox{\myscale}{±0.4} & -74.4\scalebox{\myscale}{±0.7} & 20.9\scalebox{\myscale}{±0.1} & -81.3\scalebox{\myscale}{±0.2} & 21.6\scalebox{\myscale}{±0.6} & -77.8\scalebox{\myscale}{±1.1} & 19.7\scalebox{\myscale}{±0.1} & -77.8\scalebox{\myscale}{±0.3} & 18.6\scalebox{\myscale}{±0.6} & -77.9\scalebox{\myscale}{±0.6} \\

    Joint   & 66.6\scalebox{\myscale}{±0.8} & - & 67.6\scalebox{\myscale}{±0.4} & NA & 78.0\scalebox{\myscale}{±0.3} & NA & 75.7\scalebox{\myscale}{±0.8} & NA & 74.5\scalebox{\myscale}{±0.3} & NA & 71.5\scalebox{\myscale}{±0.5} & NA \\

    \midrule
    \midrule

    EWC & 23.3\scalebox{\myscale}{±0.1} & -72.0\scalebox{\myscale}{±0.3\textcolor{white}{0}} & 17.3\scalebox{\myscale}{±0.4} & -74.8\scalebox{\myscale}{±1.0} & 20.8\scalebox{\myscale}{±0.3} & -80.9\scalebox{\myscale}{±0.2} & 22.4\scalebox{\myscale}{±0.6} & -76.1\scalebox{\myscale}{±0.8} & 20.6\scalebox{\myscale}{±0.2} & -77.9\scalebox{\myscale}{±0.6} & 18.0\scalebox{\myscale}{±0.3} & -76.6\scalebox{\myscale}{±0.9} \\

    MAS & 24.0\scalebox{\myscale}{±2.4} & -70.5\scalebox{\myscale}{±4.3\textcolor{white}{0}} & 16.8\scalebox{\myscale}{±5.1} & -69.8\scalebox{\myscale}{±5.0} & 18.9\scalebox{\myscale}{±2.5} & -77.4\scalebox{\myscale}{±3.0} & 21.1\scalebox{\myscale}{±5.0} & -75.5\scalebox{\myscale}{±7.7} & 18.9\scalebox{\myscale}{±3.4} & -74.0\scalebox{\myscale}{±3.2} & 19.8\scalebox{\myscale}{±2.3} & -71.5\scalebox{\myscale}{±1.1} \\

    GEM & 23.3\scalebox{\myscale}{±3.2} & -71.7\scalebox{\myscale}{±5.6\textcolor{white}{0}} & 20.1\scalebox{\myscale}{±3.4} & -69.2\scalebox{\myscale}{±2.8} & 21.7\scalebox{\myscale}{±2.3} & -80.6\scalebox{\myscale}{±2.1} & 21.1\scalebox{\myscale}{±4.2} & -77.4\scalebox{\myscale}{±4.3} & 20.0\scalebox{\myscale}{±2.5} & -77.4\scalebox{\myscale}{±2.1} & 19.4\scalebox{\myscale}{±1.8} & -76.1\scalebox{\myscale}{±0.7} \\

    LwF & 23.7\scalebox{\myscale}{±2.9} & -72.5\scalebox{\myscale}{±1.3\textcolor{white}{0}} & 17.0\scalebox{\myscale}{±0.7} & -73.8\scalebox{\myscale}{±0.7} & 20.2\scalebox{\myscale}{±0.2} & -80.7\scalebox{\myscale}{±0.2} & 20.1\scalebox{\myscale}{±0.2} & -78.6\scalebox{\myscale}{±0.6} & 19.8\scalebox{\myscale}{±0.2} & -77.9\scalebox{\myscale}{±0.4} & 18.8\scalebox{\myscale}{±0.3} & -76.0\scalebox{\myscale}{±0.7} \\

    \midrule

    TWP & 23.5\scalebox{\myscale}{±0.1} & -71.0\scalebox{\myscale}{±0.5\textcolor{white}{0}} & 16.0\scalebox{\myscale}{±3.3} & -71.0\scalebox{\myscale}{±1.6} & 20.0\scalebox{\myscale}{±2.2} & -79.0\scalebox{\myscale}{±0.7} & 20.2\scalebox{\myscale}{±2.0} & -79.0\scalebox{\myscale}{±1.0} & 18.8\scalebox{\myscale}{±3.4} & -74.4\scalebox{\myscale}{±1.2} & 18.2\scalebox{\myscale}{±2.1} & -75.2\scalebox{\myscale}{±1.0} \\

    ER-GNN & 23.3\scalebox{\myscale}{±1.4} & -64.8\scalebox{\myscale}{±3.8\textcolor{white}{0}} & 22.7\scalebox{\myscale}{±2.2} & -66.3\scalebox{\myscale}{±2.9} & 28.7\scalebox{\myscale}{±3.0} & -66.3\scalebox{\myscale}{±3.7} & 23.9\scalebox{\myscale}{±1.7} & -72.9\scalebox{\myscale}{±2.8} & 24.8\scalebox{\myscale}{±2.7} & -68.8\scalebox{\myscale}{±3.9} & 24.7\scalebox{\myscale}{±4.7} & -67.9\scalebox{\myscale}{±5.8} \\

    SSM & 24.1\scalebox{\myscale}{±7.8} & -36.4\scalebox{\myscale}{±13.1} & 22.1\scalebox{\myscale}{±3.6} & -35.7\scalebox{\myscale}{±5.8} & 15.6\scalebox{\myscale}{±3.3} & -31.0\scalebox{\myscale}{±4.1} & 25.3\scalebox{\myscale}{±2.6} & -45.7\scalebox{\myscale}{±3.8} & 25.7\scalebox{\myscale}{±2.8} & -39.3\scalebox{\myscale}{±3.3} & 16.1\scalebox{\myscale}{±5.7} & -33.9\scalebox{\myscale}{±4.8} \\

    DeLoMe & 49.3\scalebox{\myscale}{±0.1} & \textcolor{white}{0}-7.7\scalebox{\myscale}{±0.1\textcolor{white}{0}} & 58.2\scalebox{\myscale}{±5.1} & \textcolor{white}{0}-9.6\scalebox{\myscale}{±8.5} & 70.2\scalebox{\myscale}{±4.1} & \textcolor{white}{0}-1.0\scalebox{\myscale}{±0.1} & 73.4\scalebox{\myscale}{±4.3} & \textcolor{white}{0}-1.1\scalebox{\myscale}{±0.2} & 63.2\scalebox{\myscale}{±5.7} & \textcolor{white}{0}-3.3\scalebox{\myscale}{±7.1} & 64.2\scalebox{\myscale}{±2.2} & \textcolor{white}{0}-4.8\scalebox{\myscale}{±5.9} \\

    TPP & 52.6\scalebox{\myscale}{±1.8} & \textbf{\textcolor{white}{-0}0.0\scalebox{\myscale}{±0.0\textcolor{white}{0}}} & 49.7\scalebox{\myscale}{±1.5} & \textbf{\textcolor{white}{-0}0.0\scalebox{\myscale}{±0.0}} & 57.1\scalebox{\myscale}{±2.5} & \textbf{\textcolor{white}{-0}0.0\scalebox{\myscale}{±0.0}} & 53.0\scalebox{\myscale}{±2.9} & \textbf{\textcolor{white}{-0}0.0\scalebox{\myscale}{±0.0}} & 56.7\scalebox{\myscale}{±1.0} & \textbf{\textcolor{white}{-0}0.0\scalebox{\myscale}{±0.0}} & 48.3\scalebox{\myscale}{±2.4} & \textbf{\textcolor{white}{-0}0.0\scalebox{\myscale}{±0.0}} \\

    PDGNNs & 52.4\scalebox{\myscale}{±0.5} & -15.8\scalebox{\myscale}{±0.6\textcolor{white}{0}} & 53.5\scalebox{\myscale}{±0.3} & \textcolor{white}{0}-7.4\scalebox{\myscale}{±0.3} & 65.5\scalebox{\myscale}{±0.6} & -11.4\scalebox{\myscale}{±0.7} & 65.5\scalebox{\myscale}{±0.5} & \textcolor{white}{0}-7.2\scalebox{\myscale}{±0.8} & 64.3\scalebox{\myscale}{±0.3} & \textcolor{white}{0}-8.2\scalebox{\myscale}{±0.3} & 60.2\scalebox{\myscale}{±0.2} & \textcolor{white}{0}-7.2\scalebox{\myscale}{±0.4} \\

    GraphKeeper & \underline{69.2\scalebox{\myscale}{±0.3}} & \textcolor{white}{0}-0.4\scalebox{\myscale}{±0.2\textcolor{white}{0}} & \underline{73.1\scalebox{\myscale}{±1.1}} & \textcolor{white}{0}-2.8\scalebox{\myscale}{±0.7} & \textbf{80.6\scalebox{\myscale}{±0.4}} & \textcolor{white}{-0}0.0\scalebox{\myscale}{±0.1} & \textbf{79.9\scalebox{\myscale}{±0.5}} & \textcolor{white}{0-}1.0\scalebox{\myscale}{±0.5} & \textbf{75.5\scalebox{\myscale}{±0.9}} & \textcolor{white}{-0}0.1\scalebox{\myscale}{±0.5} & \underline{77.5\scalebox{\myscale}{±0.7}} & \textcolor{white}{0}-0.1\scalebox{\myscale}{±0.5} \\

    \midrule

    \textbf{\ourmethod} & \textbf{70.5\scalebox{\myscale}{±0.9}} & \textbf{\textcolor{white}{-0}0.0\scalebox{\myscale}{±0.0\textcolor{white}{0}}} & \textbf{76.6\scalebox{\myscale}{±1.4}} & \textbf{\textcolor{white}{-0}0.0\scalebox{\myscale}{±0.0}} & \underline{80.5\scalebox{\myscale}{±1.1}} & \textbf{\textcolor{white}{-0}0.0\scalebox{\myscale}{±0.0}} & \underline{78.7\scalebox{\myscale}{±1.7}} & \textbf{\textcolor{white}{-0}0.0\scalebox{\myscale}{±0.0}} & \underline{75.3\scalebox{\myscale}{±1.4}} & \textbf{\textcolor{white}{-0}0.0\scalebox{\myscale}{±0.0}} & \textbf{77.9\scalebox{\myscale}{±1.1}} & \textbf{\textcolor{white}{-0}0.0\scalebox{\myscale}{±0.0}} \\

    \bottomrule
    \end{tabular}}
  \caption{Average performance (\%) across different incremental orders in the Domain-IL setting.
AA denotes Average Accuracy and AF denotes Average Forgetting. ± represents the standard deviation. The best results are indicated in \textbf{bold} and the runner-ups are \underline{underlined}.}
\label{tab:domain-il-main}
\end{table*}

\noindent\textbf{Analysis.}
The results in Table~\ref{tab:domain-il-main} indicate that \ourmethod attains competitive accuracy with zero forgetting across all six Domain-IL groups. We highlight several observations. First, classical continual learning baselines (Fine-Tune, EWC, MAS, GEM, LwF) collapse under cross-domain drift, which is consistent with the analysis that strong topological and feature shifts between domains exceed the capacity of regularization-based remedies. Second, replay-based and forget-free graph methods (DeLoMe, TPP, PDGNNs) recover a substantial portion of the accuracy, but they still suffer from non-trivial forgetting in most groups, while TPP exhibits zero forgetting at the cost of noticeably lower average accuracy. Third, \ourmethod is on par with the most recent Domain-IL method GraphKeeper, achieving the best AA on Groups~1, 2, and~6 and the runner-up AA on Groups~3, 4, and~5, while being the only method that attains an AF of exactly zero across all six groups. The signature bank effectively captures cross-domain distribution shifts at the coarse level, the hypernetwork synthesizes a compatible classifier head for each domain, and the class anchors continue to provide within-task discrimination even when the underlying graph source changes. Together, these observations confirm that the architectural choices in \ourmethod are not specific to class-incremental drift, and that the framework adapts to graph streams whose drift originates from heterogeneous domains.

\subsection{Additional Results of Parameter Study} \label{ap:add}

\begin{figure*}[t]
    \begin{minipage}{0.5\textwidth}
        \centering
        \includegraphics[width=\linewidth]{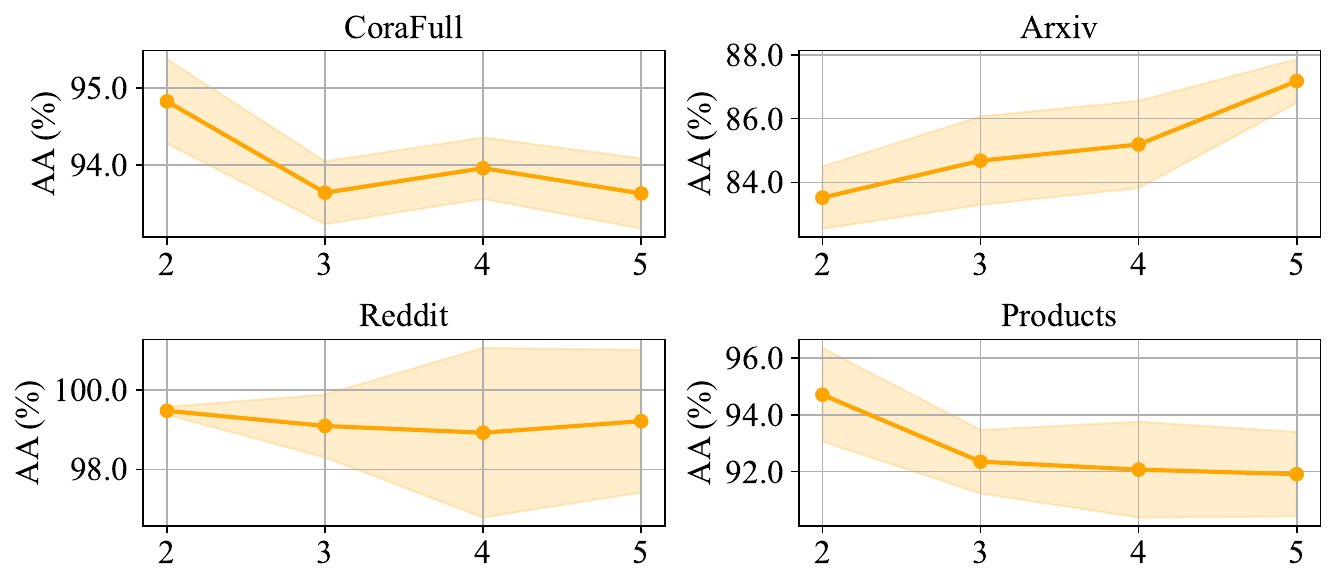}
        \vspace{-2em}
        \caption{The sensitivity of SGC layers.}
        \label{fig:sensi-layer}
    \end{minipage}
    \begin{minipage}{0.5\textwidth}
        \centering
        \includegraphics[width=\linewidth]{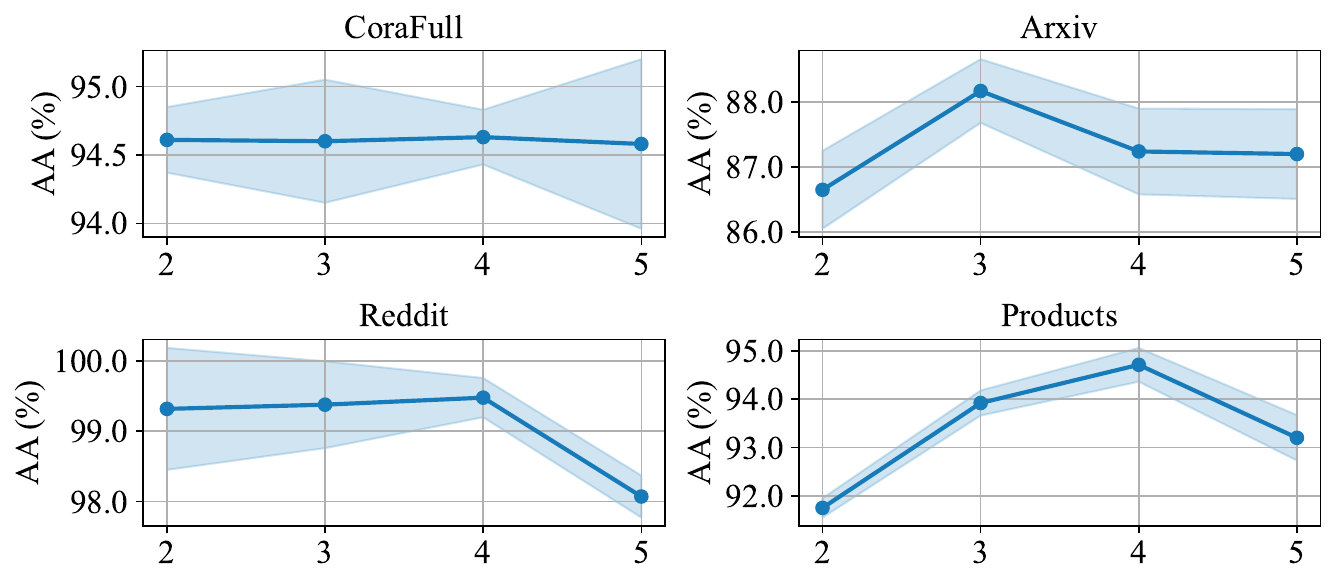}
        \vspace{-2em}
        \caption{{The sensitivity of parameter $K$.}}
        \label{fig:sensi-k}
    \end{minipage}
\vspace{-1em}
\end{figure*}
\noindent \textbf{Sensitivity Analysis of SGC Layers.}  
To study the sensitivity of the number of layers in the SGC backbone of \ourmethod, we vary it within $\{2,3,4,5\}$. The AA corresponding to different choices is reported in the left panel of Figure~\ref{fig:sensi-layer}.  
The results indicate that \ourmethod is robust to reasonable choices of SGC layers, while careful tuning remains important for strong performance.

\noindent {\textbf{Sensitivity Analysis of Order $K$.}}
{To study sensitivity to the propagation order $K$, we sweep $K$ and report the results in the right panel of Figure~\ref{fig:sensi-k}. The results show sensitivity to this choice while remaining within a reasonable range across datasets.}


\section{Broader Impacts}
 
Distribution shift over time is a pervasive feature of graphs that arise in academic, e-commerce, social, and infrastructure applications, where new entities and relations continuously emerge. Methods that adapt efficiently to such drift therefore have a broad practical relevance, and a lean adaptation framework like \ourmethod can lower the cost and friction of keeping deployed graph models up to date.
 
Several aspects of this work carry positive externalities. The trainable parameter budget of \ourmethod stays nearly constant as the task stream grows, which translates into reduced compute and energy consumption relative to approaches whose model size scales linearly with the number of tasks. Because the framework is rehearsal-free and conditions classifier synthesis solely on summaries of the current task, no historical raw data needs to be retained for adaptation, which is favorable from a data minimization and privacy perspective. The same architecture also generalizes across Class-IL and Domain-IL settings, which lowers the engineering burden of supporting heterogeneous graph streams in real systems.
 
As with any continual learning system, downstream applications should be evaluated in their specific deployment context, in particular when the underlying graphs encode information about individuals or sensitive interactions. Our experiments are conducted on standard public benchmarks, and any further deployment should follow the data-handling, fairness, and accountability standards of the target domain. We do not foresee impacts unique to this work beyond those generally associated with graph learning research, and we expect the efficiency and privacy-friendly characteristics outlined above to be the primary practical implications.


\end{document}